%% file: iclr2027_conference.tex
\documentclass{article} % For LaTeX2e
\usepackage{iclr2027_conference,times}

\input{math_commands.tex}

\usepackage{hyperref}
\usepackage{url}
\usepackage{graphicx} 

\usepackage{booktabs,multirow}
\usepackage{tabularx}
\usepackage{wrapfig}
\usepackage{placeins}

\usepackage{amsmath}
\usepackage{stackengine}
\usepackage{graphicx} 

\usepackage{hyperref} % Load this package if you haven't already
\hypersetup{
    colorlinks=true,   % Activates colored text instead of boxes
    urlcolor=blue,     % Sets the color for \url{} commands
    linkcolor=red,     % Optional: Sets color for internal links (figures/equations)
    citecolor=green    % Optional: Sets color for citations
}

\usepackage{float}

\title{Spatial World Model: Spatially Structured Latent Dynamics and Planning}
\author{
{\fontsize{10}{12}\selectfont\bfseries
\hspace{-3pt}Chi-Yao Huang\textsuperscript{1,*} \quad
Xiangrui Liu\textsuperscript{1,*} \quad
Sangmin Jung\textsuperscript{1,3} \quad
Aayush Atul Verma\textsuperscript{1}}
\\ [0.4em]
{\fontsize{10}{12}\selectfont\bfseries
Shlok Mohanty\textsuperscript{1} \quad
Duo Lu\textsuperscript{2} \quad
Yezhou Yang\textsuperscript{1,3}}
\\[0.4em]
\textsuperscript{1}Arizona State University \quad
\textsuperscript{2}Rider University \quad
\textsuperscript{3}Amazon
\\[0.4em]
\texttt{\{cy.huang, xiangrui, sjung61, averma90, smohan62, yz.yang\}@asu.edu}
\\
\texttt{\{dlu\}@rider.edu}
\\[0.2em]
{\small\textsuperscript{*}Equal contribution}
\vspace{-10pt}
}

\iclrfinalcopy % Uncomment for camera-ready version, but NOT for submission.
\begin{document}

\maketitle

\input{sec/0_abstract}

\input{sec/1_intro}

\input{sec/2_related}

\input{sec/3_method}

\input{sec/4_experiment}
\input{sec/6_conclusion}

\input{sec/7_acknowledgment}
\input{sec/8_ai_use_statement}

\input{sec/9_reproducibility_statement}

\bibliography{iclr2027_conference}
\bibliographystyle{iclr2027_conference}

\clearpage
\appendix
% \section{Appendix}
\input{sec/Appendix}

\end{document}

%% file: math_commands.tex
\usepackage{amsmath,amsfonts,bm}

\def\eqref#1{equation~\ref{#1}}
\def\1{\bm{1}}

\DeclareMathAlphabet{\mathsfit}{\encodingdefault}{\sfdefault}{m}{sl}
\SetMathAlphabet{\mathsfit}{bold}{\encodingdefault}{\sfdefault}{bx}{n}

%% file: sec/0_abstract.tex
\begin{abstract}

Latent world models have emerged as a compelling approach to learning environment dynamics through reward-free representation learning. However, their latent dynamics often remain entangled and geometrically unstructured, limiting their interpretability and utility for downstream planning. In this paper, we introduce \emph{Spatial World Model} (SWM), a framework for learning spatially structured latent dynamics. SWM structures the latent space through two complementary geometric properties: orthogonality and directional ordering. Orthogonality enforces mutually orthogonal latent directions, while directional ordering arranges each latent-transition projection according to its corresponding state-transition component. These properties yield a spatially structured latent space that reflects the spatial organization of the environment. Building on this structure, we construct a goal-directed latent heuristic by projecting the current-to-goal latent displacement onto the learned directions. We incorporate this heuristic into \emph{Spatial-Aware Latent Planning} (SLP), which guides search over a latent roadmap and composes local world-model predictions into long-horizon plans. 
Experiments on OGBench PointMaze validate the spatial structure learned by SWM and show that SLP outperforms comparison methods at larger goal offsets and longer execution horizons.
% Experiments on OGBench PointMaze validate the spatial structure learned by SWM and show that SLP substantially improves planning performance across increasing goal offsets and execution horizons.

\end{abstract}

%% file: sec/1_intro.tex
\section{Introduction}

\begin{figure}[t] \centering \includegraphics[width=0.95\linewidth]{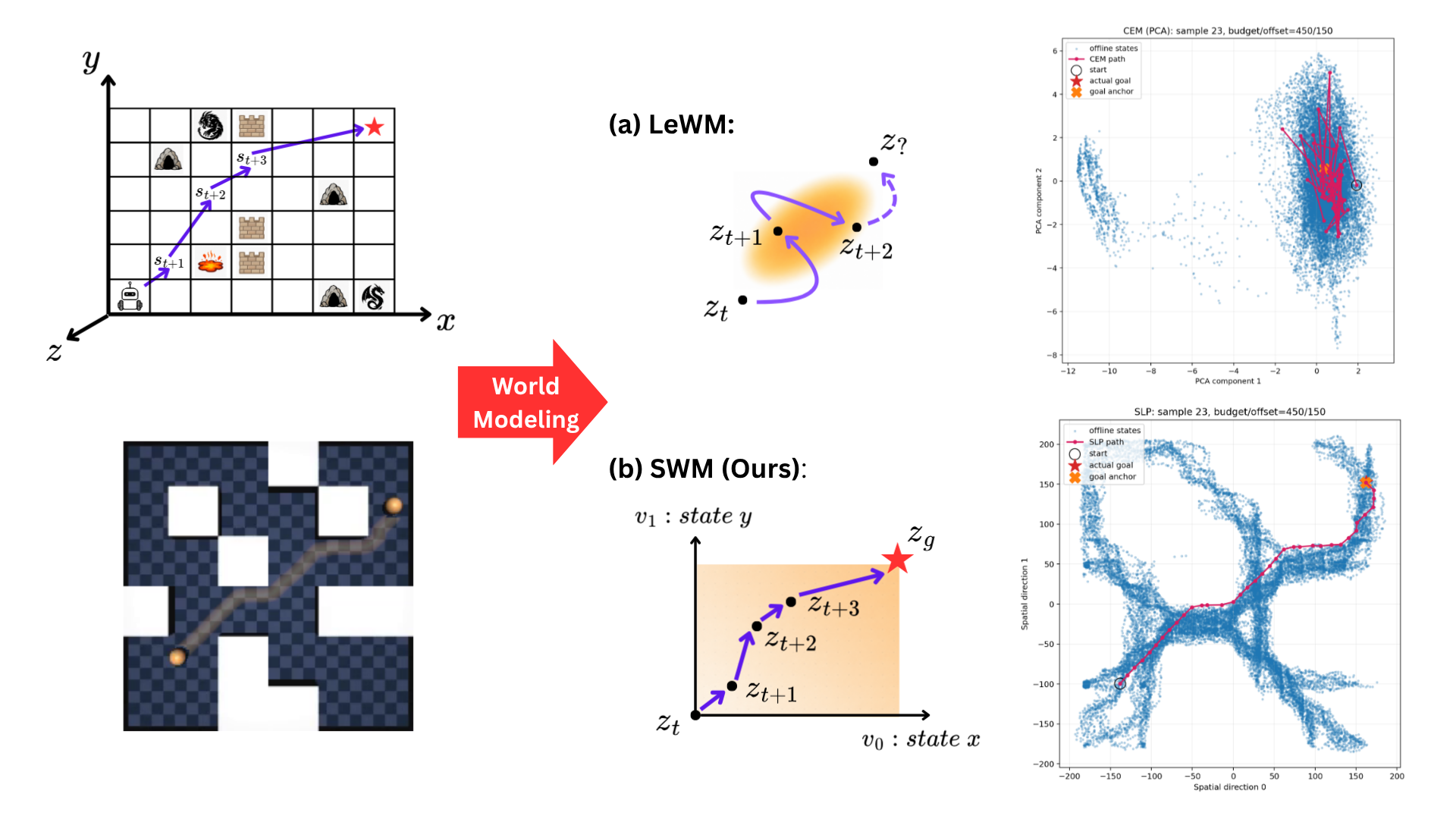} 
\caption{
\textbf{Conceptual comparison and planning example for LeWM and SWM.}
The left column illustrates spatial transitions and the PointMaze task used in the planning example.
\textbf{(a)} LeWM learns predictive latent dynamics without explicitly organizing latent-transition geometry. The latent states provide little correspondence to the spatial structure of the environment.
%%, and the CEM path remains confined to a small region.
\textbf{(b)} SWM organizes latent-transition vectors through orthogonality and directional ordering. The learned spatial directions reflect the spatial organization of the environment and allow SLP to construct a goal-directed path. 
%%Both planning visualizations use sample 23 with a planning budget of 450 and a goal offset of 150.
}

\label{fig:swm_main} 
\end{figure}

% \section{Introduction}

World models (WMs) learn internal representations of an environment and predict how these representations evolve under actions. These predictions enable an agent to reason about potential future states. However, accurate prediction alone does not ensure that a representation provides clear geometric guidance for planning. When latent transitions are entangled and geometrically unstructured, a planner cannot directly infer how movement in latent space relates to spatial movement in the environment. This motivates organizing predictive latent dynamics so that their geometry also reflects spatial movement.

Joint-Embedding Predictive Architectures (JEPAs)~\citep{I-JEPA} provide a natural foundation for predictive latent world modeling. JEPA-style world models predict future representations directly in latent space, avoiding pixel-level reconstruction and task-specific reward supervision. Recent approaches improve representation quality and predictive stability through distributional regularization~\citep{LeWM}, pretrained visual representations~\citep{DINOv3,DINO-WM}, and other latent constraints~\citep{PLDM}. Nevertheless, these objectives do not explicitly organize latent dynamics according to spatial movement in the environment. Accurate latent prediction may therefore coexist with a geometry that provides little directional guidance for long-horizon planning.

Inspired by evidence that the hippocampal--entorhinal system forms structured representations of locations and routes~\citep{brain_spatial}, we introduce the \emph{Spatial World Model} (SWM). SWM uses spatial state transitions to organize latent-transition vectors along learned directions. It imposes two complementary geometric properties: \emph{orthogonality} and \emph{directional ordering}. SWM learns one latent direction for each spatial state-transition component and enforces mutual orthogonality among these directions, while directional ordering organizes the projected transitions according to the corresponding state-transition values. These properties produce a spatially structured latent space that reflects the spatial organization of the environment (Fig.~\ref{fig:swm_main}).

This spatial structure also offers direct guidance for planning. Latent world-model planners commonly rely on sampling-based trajectory optimization, such as CEM~\citep{CEM,PlaNet} or MPPI~\citep{TD-MPC,TD-MPC2}, to search over action sequences. While these methods can be effective, their search procedures operate without explicitly exploiting the spatial structure of learned latent transitions. In SWM, we construct a goal-directed latent heuristic by projecting the current-to-goal latent displacement onto the learned directions. We incorporate this heuristic into \emph{Spatial-Aware Latent Planning} (SLP), which guides search over a latent roadmap and composes local world-model predictions into long-horizon plans.

We evaluate SWM on OGBench PointMaze \emph{Medium}, \emph{Large}, and \emph{Giant}~\citep{OGBench}. Our experiments examine the geometry of the learned latent dynamics, long-horizon planning performance, and landmark-retrieval efficiency. The results show that SWM learns orthogonal and directionally ordered latent dynamics. SLP outperforms comparison methods at larger goal offsets and longer horizons, while projected-space retrieval reduces landmark-matching cost without degrading planning performance.

Our contributions are summarized as follows:
\begin{itemize}

\item We introduce the \emph{Spatial World Model}, which learns spatially structured latent dynamics that reflect the spatial organization of the environment through orthogonality and directional ordering.

\item Building on this structure, we develop \emph{Spatial-Aware Latent Planning}, which constructs a goal-directed heuristic, guides search over a latent roadmap, and composes local world-model predictions into long-horizon plans.

\item We evaluate SWM and SLP on OGBench PointMaze, showing that SWM learns the intended spatial structure and that SLP outperforms comparison methods over longer planning horizons. We further show that kNN retrieval in the projected transition space accelerates landmark matching without degrading planning performance.

\end{itemize}

%% file: sec/2_related.tex
\section{Related Work}

\paragraph{Reward-Free Latent World Models.}
Classical world models combine latent dynamics with reconstruction, reward prediction, or control objectives~\citep{WorldModels,Dreamer,DreamerV2,Muzero,TD-MPC,TD-MPC2}. JEPAs instead learn representations by predicting target embeddings without reconstructing observations~\citep{I-JEPA,V-JEPA,V-JEPA2}. Reward-free latent world models extend this principle through pretrained visual features, distributional regularization, and auxiliary latent objectives~\citep{DINO-WM,LeWM,PLSM}. These approaches primarily emphasize predictive accuracy and representation quality, while the spatial organization of their latent dynamics remains implicit. SWM builds on this predictive paradigm. In addition to predicting future representations, it explicitly aligns latent geometry with spatial state structure.

\paragraph{Structured Latent Dynamics.}
Prior work structures latent dynamics through object factorization~\citep{C-SWM,C-JEPA}, discrete representations~\citep{IRIS}, or simplified action effects~\citep{PLSM}. These formulations introduce useful structure for representing objects, actions, or discrete dynamics. SWM addresses a complementary aspect by organizing latent dynamics according to the spatial structure of the environment.

\paragraph{Planning in Learned Latent Spaces.}
Latent world models commonly optimize action sequences using CEM or MPPI~\citep{CEM,Dreamer,DINO-WM,LeWM,TD-MPC,TD-MPC2}. These sampling-based planners search directly over predicted rollouts without requiring an explicit global latent map. Other approaches introduce latent connectivity or geometry: LSR~\citep{LSR} and L3P~\citep{L3P} construct latent roadmaps, while TSLP~\citep{TSLP} straightens latent trajectories. AdaJEPA~\citep{AdaJEPA} adapts the model during control, and RC-Aux~\citep{RC-aux} learns budget-conditioned reachability. SWM connects these perspectives by learning spatial coordinates jointly with predictive dynamics and using them for transition matching, heuristic roadmap search, and efficient landmark retrieval.

%% file: sec/3_method.tex
\section{Method} 
\label{sec:method}

Spatial World Model (SWM) has three components. First, an
action-conditioned latent world model encodes observations and predicts their future representations. Second, our \emph{State-Transition-Ranked Orthogonal Latent Construction} organizes latent-transition vectors using spatial state transitions. It learns one latent direction for each spatial state-transition component, encourages mutual orthogonality among these directions, and orders projected transitions by the associated component values. Third, \emph{Spatial-Aware Latent Planning} (SLP) uses the learned directions to connect local world-model predictions to offline latent landmarks and construct a goal-directed heuristic that guides long-horizon search over a latent roadmap.

\subsection{Latent World Model}
\label{sec:latent_world_model}

We build SWM on an action-conditioned latent world model with an observation encoder $Enc(\cdot)$ and a latent predictor $Pred(\cdot,\cdot)$. Given a transition $(o_t,a_t,o_{t+1})$, the encoder maps the current observation to a latent representation, while the next observation provides a stop-gradient prediction target:
\begin{equation}
z_t = Enc(o_t),
\qquad
z_{t+1} = \operatorname{sg}\!\left(Enc(o_{t+1})\right),
\label{eq:latent_encoding}
\end{equation}
where $\operatorname{sg}(\cdot)$ denotes the stop-gradient operation. The predictor takes the current latent representation $z_t$ and action $a_t$ and predicts the next latent representation:
\begin{equation}
\hat{z}_{t+1} = Pred(z_t,a_t).
\label{eq:latent_prediction}
\end{equation}
We train the model using the latent prediction loss
\begin{equation}
\mathcal{L}_{\mathrm{pred}}
=
\left\|
\hat{z}_{t+1}-z_{t+1}
\right\|_2^2.
\label{eq:pred_loss}
\end{equation}

SWM retains this prediction objective and additionally organizes how environment transitions are represented in latent space. Let \(s_t\in\mathbb{R}^K\) denote the spatial state associated with observation \(o_t\); for PointMaze, \(s_t=(x_t,y_t)^\top\). We define the latent transition and its corresponding spatial state transition as

% SWM retains this prediction objective and additionally organizes how environment transitions are represented in latent space. Let $s_t\in\mathbb{R}^K$ denote the spatial state associated with observation $o_t$. We define the latent transition and its corresponding spatial state transition as
\begin{equation}
\Delta z_t = z_{t+1}-z_t,
\qquad
\Delta s_t = s_{t+1}-s_t.
\label{eq:transition_definitions}
\end{equation}
The action $a_t$ remains the input to the latent predictor, while $\Delta s_t$ provides the spatial supervision used to organize $\Delta z_t$. SWM therefore imposes structure on latent-transition vectors rather than directly constraining individual latent states. 
% The spatial transition \(\Delta s_t\) is used only as training supervision for the geometric losses and is not provided to the planner at evaluation time.

\begin{figure*}[t] \centering \includegraphics[width=0.95\textwidth]{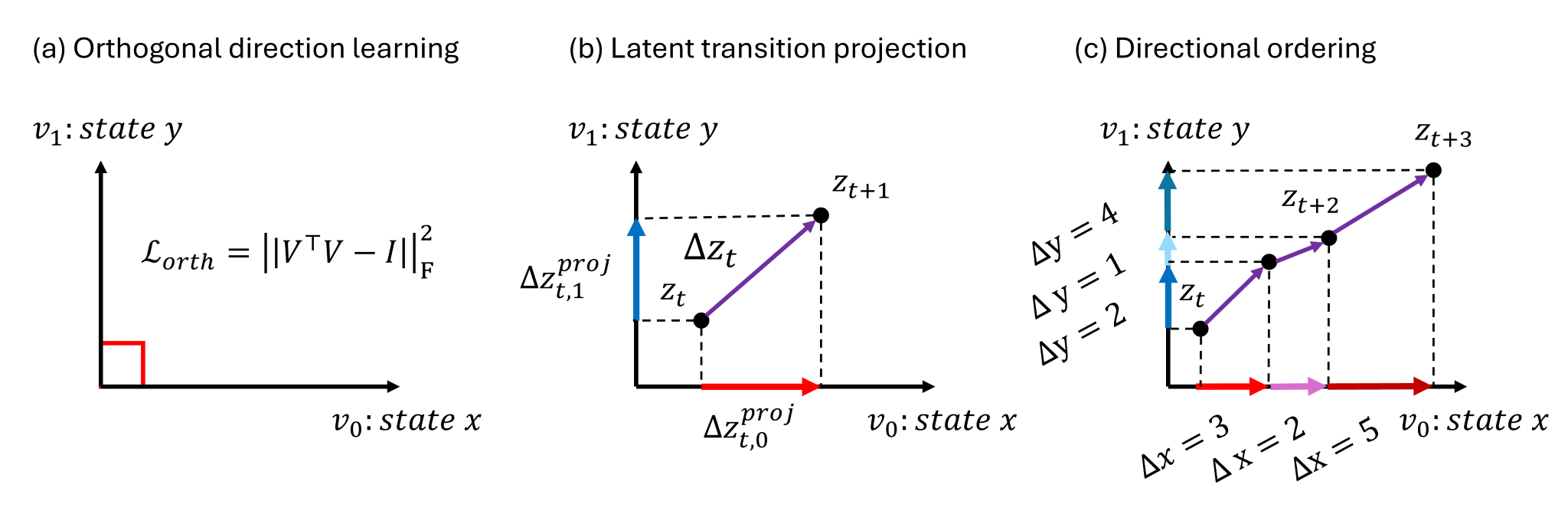} 
\caption{
\textbf{State-transition-ranked orthogonal latent construction.}
\textbf{(a)}~SWM learns mutually orthogonal spatial directions.
\textbf{(b)}~Latent transitions ($\Delta z_t$) are projected onto these directions.
\textbf{(c)}~Each projected coefficient is ordered by its corresponding state-transition component.
}
\label{fig:swm_framework} 
\end{figure*} 
% \caption{ 
% \textbf{State-transition-ranked orthogonal latent construction.} \textbf{(a) Orthogonal direction learning:} SWM learns one latent direction for each spatial state-transition component and encourages the directions to be mutually orthogonal. \textbf{(b) Latent-transition projection:} For each transition, SWM computes the latent-transition vector $\Delta z_t=z_{t+1}-z_t$ and projects it onto the learned directions. \textbf{(c) Directional ordering:} The projection along each learned direction is ordered according to the corresponding component of the spatial state transition $\Delta s_t=s_{t+1}-s_t$. This organizes latent transitions according to spatial changes in the environment. }

\subsection{State-Transition-Ranked Orthogonal Latent Construction}
\label{sec:structured_latent_dynamics}

Our central idea is to organize latent transitions according to their corresponding spatial state transitions. SWM learns one latent direction for each spatial state-transition component and encourages these directions to be mutually orthogonal. It then organizes the projected latent transitions along each direction according to the corresponding state-transition values. We achieve this through two complementary components: \emph{orthogonal direction learning} and \emph{directional ranking}.

\paragraph{Orthogonal Direction Learning.}
Let $D$ denote the latent dimension and $K$ the number of spatial state-transition components. We parameterize the learned latent directions as
\begin{equation}
V
=
[v_0,v_1,\ldots,v_{K-1}]
\in\mathbb{R}^{D\times K},
\label{eq:spatial_directions}
\end{equation}
where $v_k\in\mathbb{R}^D$ is the latent direction associated with the $k$-th spatial state-transition component. We therefore refer to the learned directions $\{v_k\}_{k=0}^{K-1}$ as \emph{spatial directions} throughout the paper. These directions are optimized jointly with the latent world model.

We encourage the learned spatial directions to be mutually orthogonal using
\begin{equation}
\mathcal{L}_{\mathrm{orth}}
=
\left\|
V^\top V-I_K
\right\|_F^2,
\label{eq:orthogonal_loss}
\end{equation}
where $I_K$ is the $K$-dimensional identity matrix. This objective encourages the spatial directions to be orthogonal and unit-normalized, as illustrated in Fig.~\ref{fig:swm_framework}(a).

Given a mini-batch of $N$ latent transitions, we first center the transitions within the mini-batch:
\begin{equation}
\tilde{\Delta z}_i
=
\Delta z_i
-
\frac{1}{N}
\sum_{j=0}^{N-1}
\Delta z_j,
\qquad
i=0,\ldots,N-1.
\label{eq:centered_latent_transition}
\end{equation}
Centering removes the mean transition within the mini-batch and allows the learned directions to capture variation across latent transitions. Because the same mean is removed from every transition, centering does not change their relative differences. We then project each centered transition onto the learned spatial directions:
\begin{equation}
\Delta z_i^{\mathrm{proj}}
=
V^\top\tilde{\Delta z}_i,
\qquad
\Delta z_{i,k}^{\mathrm{proj}}
=
v_k^\top\tilde{\Delta z}_i,
\qquad
k=0,\ldots,K-1.
\label{eq:latent_transition_projection}
\end{equation}
Here, $\Delta z_i^{\mathrm{proj}}\in\mathbb{R}^K$ is the projected latent transition, while $\Delta z_{i,k}^{\mathrm{proj}}$ is its projection along the $k$-th spatial direction. This projection is illustrated in Fig.~\ref{fig:swm_framework}(b).

\paragraph{Directional Ranking.}
With orthogonality separating the learned spatial directions, we
introduce directional ranking to organize projected latent transitions according to their corresponding spatial state-transition values.

For spatial direction \(v_k\), we consider the projected latent-transition coefficients
\(\{\Delta z_{i,k}^{\mathrm{proj}}\}_{i=0}^{N-1}\)
and their corresponding spatial state-transition values
\(\{\Delta s_{i,k}\}_{i=0}^{N-1}\).
We use a signed variant of Rank-N-Contrast (RnC)~\citep{RNC} to align their directional orderings. The directional-ranking loss is
\begin{equation}
\mathcal{L}_{\mathrm{rank}}
=
\frac{1}{K}
\sum_{k=0}^{K-1}
\mathcal{L}_{\mathrm{sRnC}}
\left(
\{\Delta z_{i,k}^{\mathrm{proj}}\}_{i=0}^{N-1},
\{\Delta s_{i,k}\}_{i=0}^{N-1}
\right).
\label{eq:directional_ranking_loss}
\end{equation}
In particular, for two transitions \(j\) and \(\ell\), the signed ranking objective encourages
\begin{equation}
\Delta s_{j,k}
<
\Delta s_{\ell,k}
\quad\Longrightarrow\quad
\Delta z_{j,k}^{\mathrm{proj}}
<
\Delta z_{\ell,k}^{\mathrm{proj}}.
\label{eq:directional_ordering}
\end{equation}
Thus, the projected coefficient increases monotonically with its corresponding spatial state-transition component. Unlike unsigned distance ranking, the signed objective also fixes the orientation of each spatial direction and penalizes reversed or folded orderings. Appendix~\ref{app:direction_sign_correction} details the complete signed RnC formulation and includes an accompanying explanation.

More generally, the learned spatial directions establish a component-wise ordering correspondence (see Fig.~\ref{fig:swm_framework}(c)):
\begin{equation}
\Delta z_i^{\mathrm{proj}}
=
V^\top\tilde{\Delta z}_i
\sim
\Delta s_i,
\label{eq:spatial_ordering_correspondence}
\end{equation}
where \(\sim\) denotes directional ordering rather than numerical equality or proportionality.

Orthogonality and directional ranking provide complementary structure to the latent dynamics. Orthogonality makes the learned spatial directions mutually orthogonal, while directional ranking associates each direction with a spatial state-transition component and organizes projected transitions along that direction. The complete SWM training objective is
\begin{equation}
\mathcal{L}_{\mathrm{SWM}}
=
\mathcal{L}_{\mathrm{pred}}
+
\lambda_{\mathrm{orth}}\mathcal{L}_{\mathrm{orth}}
+
\lambda_{\mathrm{rank}}\mathcal{L}_{\mathrm{rank}},
\label{eq:swm_loss}
\end{equation}
where $\lambda_{\mathrm{orth}}$ and $\lambda_{\mathrm{rank}}$ control the contributions of orthogonal direction learning and directional ranking, respectively.

% \subsection{Spatial-Aware Latent Planning}
% \label{sec:slp}

% The spatial directions learned by SWM provide coordinates for comparing latent displacements. Spatial-Aware Latent Planning (SLP) uses these coordinates to connect world-model predictions to compatible roadmap landmarks and estimate the remaining displacement to the goal. Both operations are performed entirely in latent space without access to spatial state information.

\subsection{Spatial-Aware Latent Planning}
\label{sec:slp}

The spatial directions learned by SWM provide coordinates for comparing latent displacements. Building on this structure, we develop \emph{Spatial-Aware Latent Planning} (SLP), which connects local world-model predictions to compatible offline landmarks and derives a goal-directed roadmap-search heuristic from the projected landmark-to-goal displacement.
% At planning time, both operations are performed entirely in latent space without access to spatial state information.

\paragraph{Latent Roadmap.}
Given an offline observation dataset
\(\mathcal{D}_{\mathrm{off}}=\{o_i\}_{i=0}^{M-1}\), we encode each observation to construct a set of latent landmarks:
\begin{equation}
\mathcal{V}
=
\{z_i=\mathrm{Enc}(o_i)\}_{i=0}^{M-1}.
\end{equation}
These landmarks form the vertices of a directed roadmap
\(\mathcal{G}=(\mathcal{V},\mathcal{E})\), whose edges represent local transitions predicted by the world model.

Let \(\mathcal{U}\) denote a set of candidate action blocks. Starting from landmark \(z_i\), applying \(u\in\mathcal{U}\) through the latent predictor produces
\begin{equation}
\hat z_{i,u}
=
\mathrm{Pred}(z_i,u).
\end{equation}
For action blocks containing multiple actions, the predictor is applied recursively. Because \(\hat z_{i,u}\) generally does not coincide with an offline landmark, we associate it with a roadmap vertex using the learned spatial directions.

\paragraph{Spatial-Aware Roadmap Connection.}
For the transition predicted from \(z_i\) under action block \(u\), we define
\begin{equation}
\Delta\hat z_{i,u}
=
\hat z_{i,u}-z_i
\end{equation}
and project it onto the learned spatial directions:
\begin{equation}
\Delta\hat z_{i,u}^{\mathrm{proj}}
=V^\top\Delta\hat z_{i,u}
=
V^\top(\hat z_{i,u}-z_i).
\end{equation}
For each candidate landmark \(z_j\), we similarly compute
\begin{equation}
\Delta z_{i,j}
=
z_j-z_i,
\qquad
\Delta z_{i,j}^{\mathrm{proj}}
=
V^\top(z_j-z_i).
\end{equation}

\begin{figure*}[t]
\centering
\includegraphics[width=0.95\textwidth]{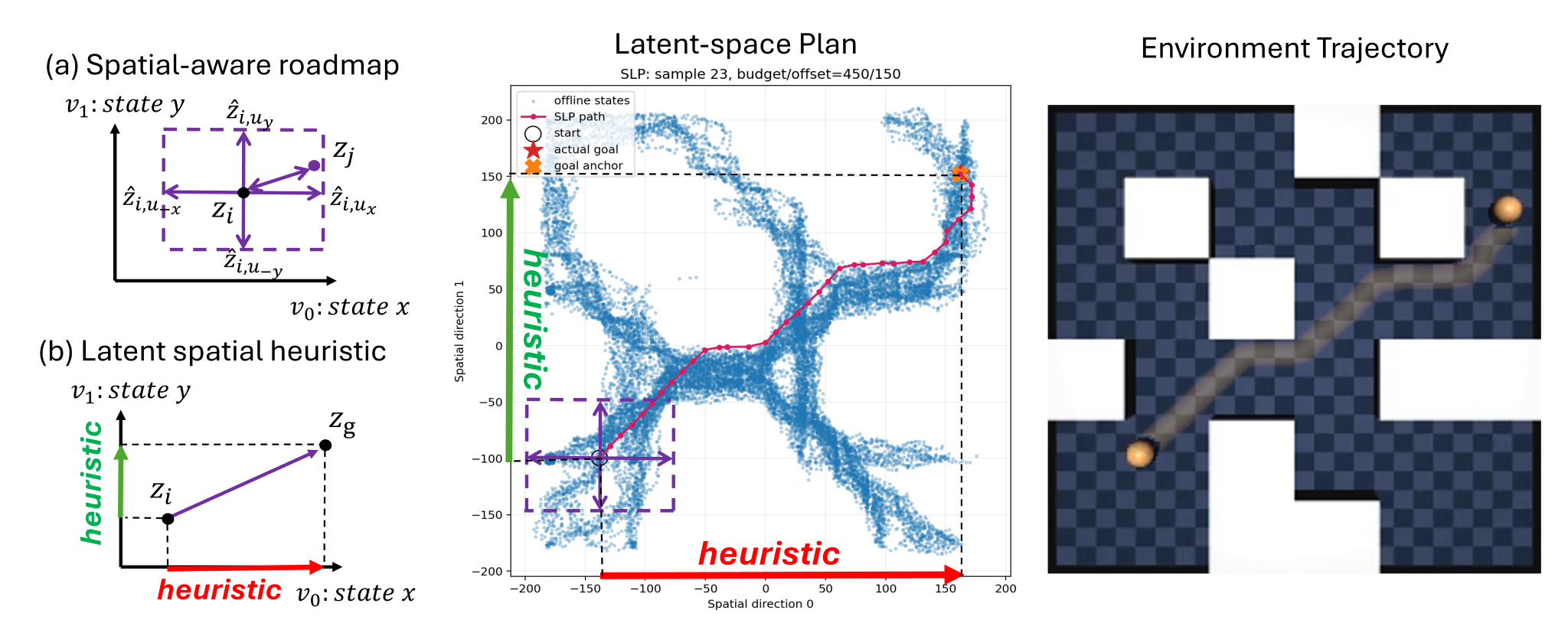}
% \caption{ \textbf{Spatial-Aware Latent Planning.} \textbf{(a)} Local world-model predictions from $z_i$ are projected onto the learned spatial directions and matched to an offline landmark $z_j$ to form roadmap edges. \textbf{(b)} The projected displacement from $z_i$ to $z_g$ defines the goal-directed latent heuristic. The center and right panels show an SLP path through the projected offline states and its corresponding trajectory in the environment. }
\caption{
\textbf{Spatial-Aware Latent Planning.}
\textbf{(a)} Projected world-model predictions are matched to compatible offline landmarks to form roadmap edges.
\textbf{(b)} Projected goal displacement defines the roadmap-search heuristic. The center and right panels show the resulting latent path and executed trajectory.
}
\label{fig:swm_spatial_planning}
\end{figure*}

We retrieve the \(k_{\mathrm{nn}}\) landmarks whose projected displacements are closest to the projected world-model prediction:
\begin{equation}
\mathcal{C}_{i,u}
=
\operatorname{kNN}_{k_{\mathrm{nn}}}
\left(
\Delta\hat z_{i,u}^{\mathrm{proj}},
\{
\Delta z_{i,j}^{\mathrm{proj}}
\}_{j=0}^{M-1}
\right).
\end{equation}
Among these candidates, we select the landmark closest to the prediction in the full latent space:
\begin{equation}
j^*(i,u)
=
\arg\min_{j\in\mathcal C_{i,u}}
\left\|z_j-\hat z_{i,u}\right\|_2.
\end{equation}
The resulting connection
\(z_i\rightarrow z_{j^*(i,u)}\) forms a directed roadmap edge associated with action block \(u\). The projected space identifies spatially compatible candidates, while the full latent space determines the final correspondence, as illustrated in Fig.~\ref{fig:swm_spatial_planning}(a).

\paragraph{Latent Spatial Heuristic.}
At planning time, we encode the current and goal observations as
\begin{equation}
z_s=\mathrm{Enc}(o_s),
\qquad
z_g=\mathrm{Enc}(o_g).
\end{equation}
We connect \(z_s\) to the roadmap using the same transition-matching procedure and associate \(z_g\) with a nearby roadmap landmark \(z_{j_g}\). The actual goal representation \(z_g\) is retained throughout planning rather than replaced by \(z_{j_g}\).

For each roadmap landmark \(z_i\), we project its displacement to the goal:
\begin{equation}
\Delta z_{i,g}^{\mathrm{proj}}
=
V^\top(z_g-z_i).
\end{equation}
The latent spatial heuristic is the magnitude of this projected displacement (see Fig.~\ref{fig:swm_spatial_planning}(b)):
\begin{equation}
h(i;z_g)
=
\left|
\Delta z_{i,g}^{\mathrm{proj}}
\right|_2
=
\left|
V^\top(z_g-z_i)
\right|_2.
\end{equation}
Because the heuristic depends only on latent representations and the learned spatial directions, it does not require the underlying spatial state during planning. Further discussion of the ordering-based nature of this heuristic is provided in Appendix~\ref{app:discussion_n_limitations}.

We use this heuristic to guide an A*-style search over the roadmap. Let \(g(i)\) denote the accumulated roadmap cost from the current representation to landmark \(z_i\). Its search priority is
\begin{equation}
\rho(i;z_g)
=
g(i)+\lambda_h h(i;z_g),
\end{equation}
where \(\lambda_h\) controls the contribution of the heuristic. The search balances accumulated roadmap cost with projected displacement to the goal and returns a sequence of landmarks and their associated action blocks, as illustrated in Fig.~\ref{fig:swm_spatial_planning}.

\paragraph{Goal Refinement.}
Because \(z_g\) may not coincide with an offline landmark, SLP follows
the heuristic-guided roadmap until the current representation enters
the goal neighborhood:
\begin{equation}
\left\|
V^\top\left(z_g-\operatorname{Enc}(o_t)\right)
\right\|_2
\le
\epsilon_g.
\end{equation}
Once this condition is satisfied, we use CEM~\citep{CEM} for one execution step toward \(z_g\), which consumes one step of the execution budget.

%% file: sec/4_experiment.tex
\begin{figure*}[t]
\centering
\includegraphics[width=0.95\textwidth]{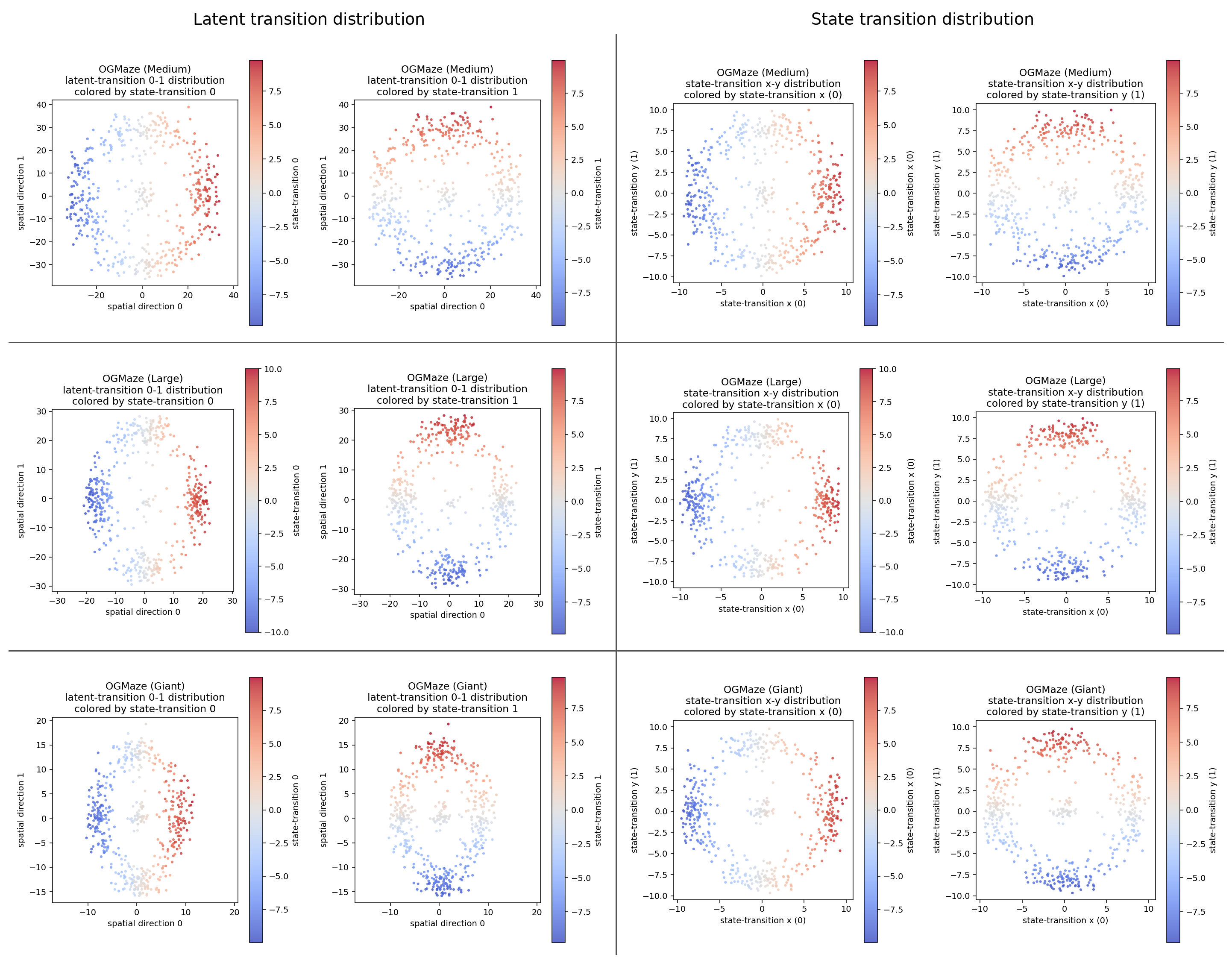}
\caption{
\textbf{Spatial directional ordering across PointMaze environments.}
Rows show OGBench PointMaze \emph{Medium}, \emph{Large}, and
\emph{Giant}. The left group shows projected latent transitions
$V^\top\tilde{\Delta z}$, and the right group shows the corresponding
spatial state transitions. Within each group, the two plots are colored
by $\Delta s_0 = \Delta x$ and $\Delta s_1 = \Delta y$, respectively.
Matching color progressions indicate preserved directional ordering.
}
\label{fig:swm_latent_transition}
\end{figure*}

\section{Experiments}
\label{sec:experiments}

We evaluate the \emph{Spatial World Model} (SWM) through three hypotheses corresponding to the central claims of our method:
\begin{enumerate}

\item[{H1:}] Does SWM learn latent dynamics that reflect the spatial organization of the environment through orthogonality and directional ordering?

\item[{H2:}] Can SLP exploit SWM's learned spatial structure for
effective long-horizon goal-directed planning?

\item[{H3:}] Does kNN retrieval in the projected transition space accelerate latent landmark matching without degrading planning performance?
\end{enumerate}

We evaluate these hypotheses on OGBench PointMaze \emph{Medium}, \emph{Large}, and \emph{Giant}~\citep{OGBench}, reporting latent geometry, planning performance across increasing goal offsets, and projected-space retrieval efficiency. Implementation details and extended-horizon results are provided in
Appendices~\ref{app:implementation} and~\ref{app:planning_extended_horizons},
respectively.

\subsection{Evaluating State-Transition-Ranked Orthogonal Latent Dynamics}
\label{sec:performance_eval}

To evaluate H1, we examine the orthogonality, directional ordering, and spatial organization of the learned latent dynamics.

\paragraph{Orthogonality of Spatial Directions.}
We compute the pairwise cosine similarities between the learned spatial directions. Across PointMaze \emph{Medium}, \emph{Large}, and \emph{Giant}, the off-diagonal similarities are approximately zero. This result confirms that SWM learns mutually orthogonal spatial directions. The complete cosine-similarity matrices are reported in Fig.~\ref{fig:swm_orthogonality} in Appendix~\ref{app:spatial_structured}.

\paragraph{Directional Ordering.}
We evaluate whether each projected latent-transition coefficient $v_k^\top\tilde{\Delta z}$ follows the ordering of its corresponding spatial state-transition component $\Delta s_k$. Following~\citet{RNC}, we quantify this ordering using Spearman's \(\rho\)~\citep{spearman} and Kendall's \(\tau\)~\citep{kendall}. Table~\ref{tab:swm_spearman} in Appendix~\ref{app:spatial_structured} shows consistently strong directional ordering across all environments, with Spearman's \(\rho \ge 0.992\) and Kendall's \(\tau \ge 0.925\). These results confirm that the learned projections preserve the ordering of their corresponding state-transition components. Detailed coefficient--transition relationships are provided in Fig.~\ref{fig:swm_relationship} in Appendix~\ref{app:spatial_structured}.

\begin{figure*}[t]
\centering
\includegraphics[width=0.95\textwidth]{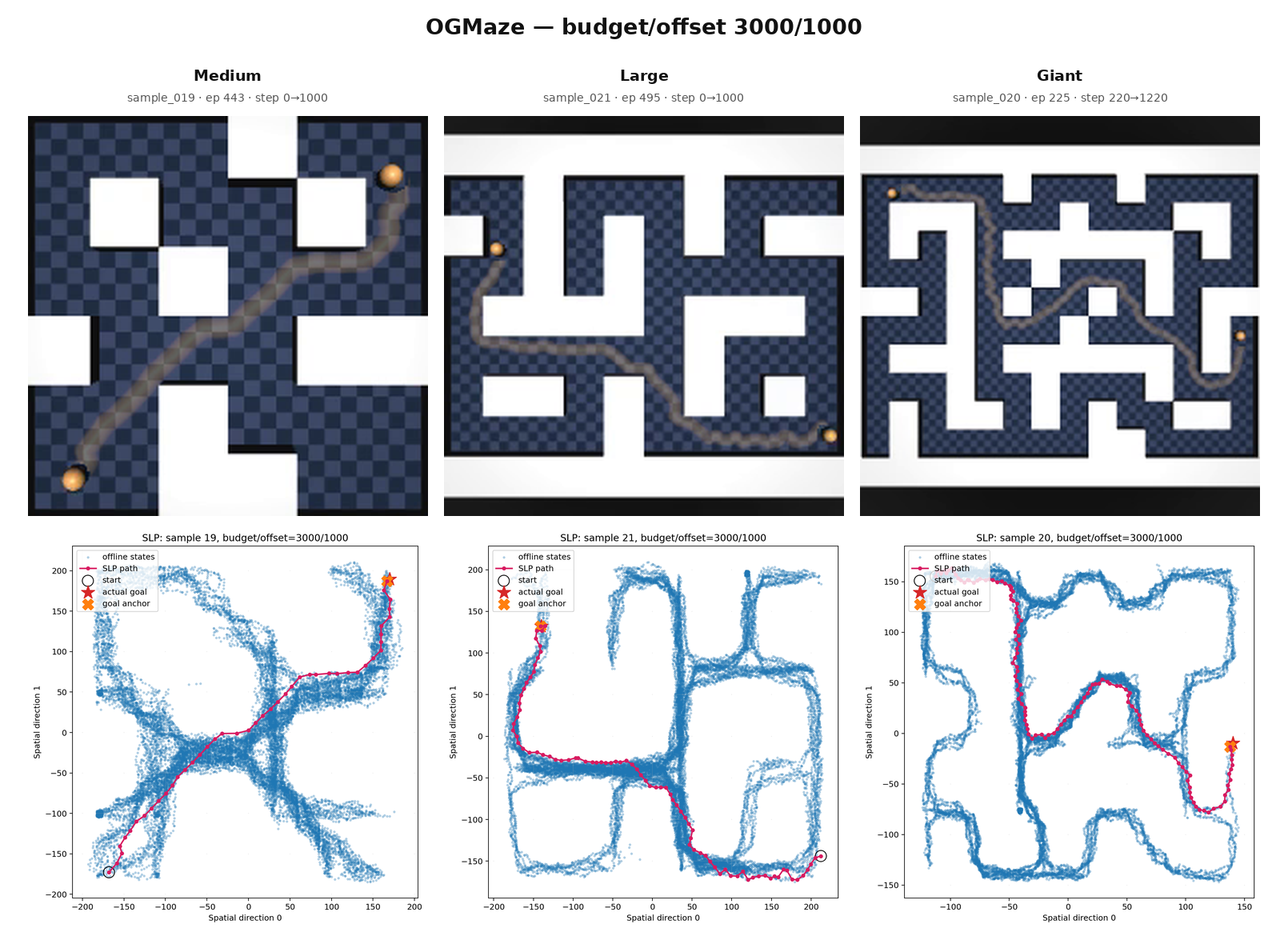}
% \caption{
% \textbf{Extended-horizon SLP trajectories and latent maps.}
% Columns correspond to PointMaze \emph{Medium}, \emph{Large}, and \emph{Giant}. The top row shows executed trajectories in the environments, and the bottom row shows the corresponding SLP paths over offline states projected onto the learned spatial directions. The correspondence between environment trajectories and latent-space routes illustrates that SWM preserves maze connectivity and supports goal-directed planning over extended horizons. Additional examples are provided in Appendix~\ref{app:planning_extended_horizons}.
% }
\caption{
\textbf{Extended-horizon SLP trajectories and latent maps.}
Columns show PointMaze \emph{Medium}, \emph{Large}, and \emph{Giant} at an execution budget/goal offset of 3000/1000. The top row shows executed trajectories and the bottom row their corresponding paths in the learned spatial coordinates. Additional examples are provided in Appendix~\ref{app:planning_extended_horizons}.
}
\label{fig:swm_latent_map}
\end{figure*}

\paragraph{Spatial Organization of Latent Dynamics.}
Figure~\ref{fig:swm_latent_transition} compares projected
latent-transition distributions with their corresponding spatial
state-transition distributions across all three PointMaze environments. Their matching color progressions show that SWM transfers the directional ordering of spatial transitions into the learned latent dynamics. Figure~\ref{fig:swm_latent_map} provides a complementary global view. The projected offline states form map-like structures that reflect environment connectivity, and the planned latent paths correspond to feasible routes through the mazes. These patterns are consistent across all three environments. 

% Together, these results provide strong support for H1, showing that SWM learns orthogonal and directionally ordered latent dynamics that reflect the spatial organization of the environment.

\subsection{Evaluating Latent Planning and Retrieval Efficiency}
\label{sec:planning_efficiency_eval}

\begin{figure*}[t]
\centering
\includegraphics[width=0.95\textwidth]{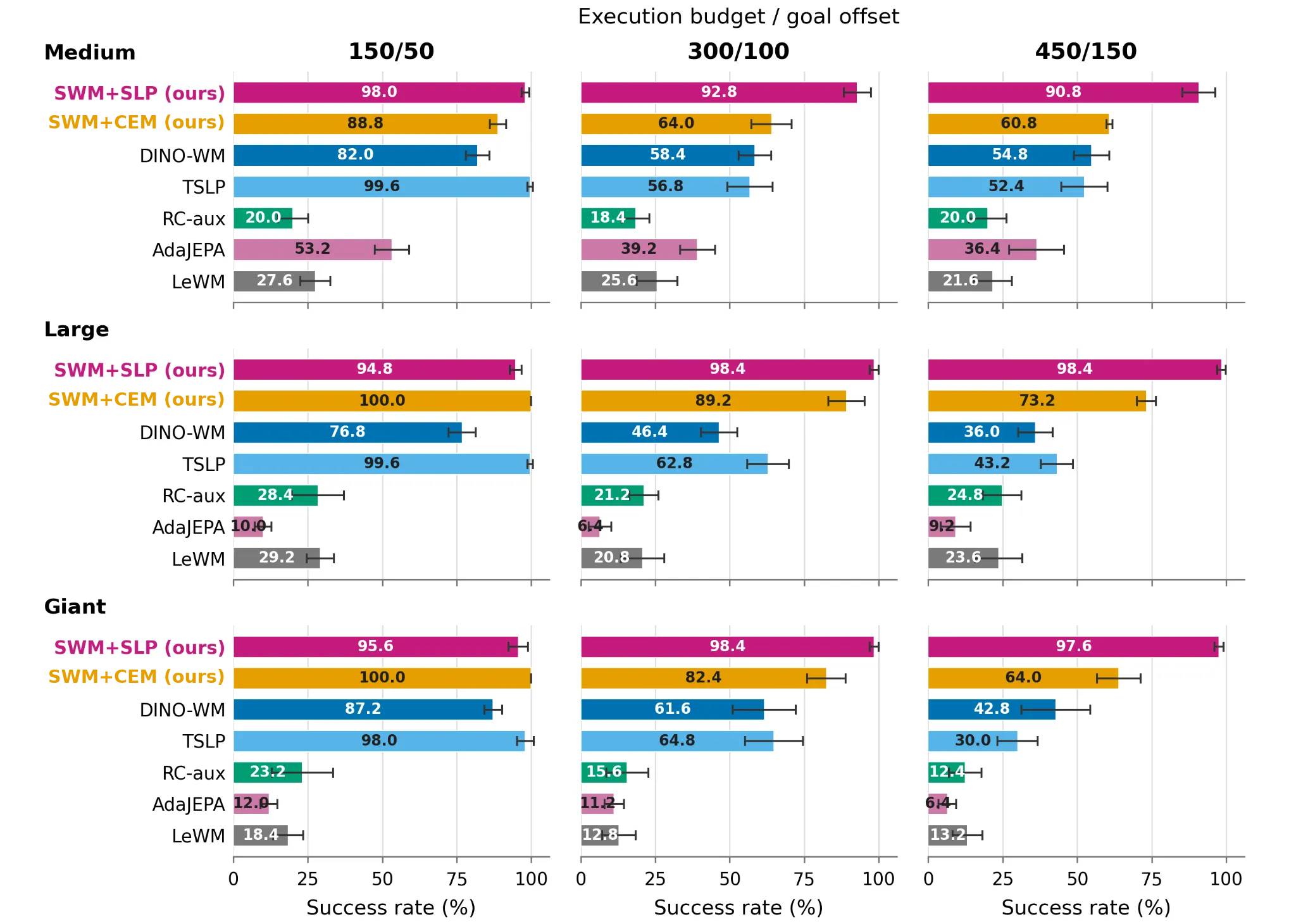}
\caption{
\textbf{Planning success on OGBench PointMaze.}
Bars report mean success rates over five evaluation seeds (42--46), and error bars denote one standard deviation. 
Columns correspond to execution-budget/goal-offset settings, and rows correspond to maze environments.
% Exact numerical results are provided in Appendix Table~\ref{tab:pointmaze_planning}. Higher is better.
}
\label{fig:swm_planning_success}
\end{figure*}

\paragraph{Latent Planning Performance.}
To evaluate H2, we follow the OGBench evaluation protocol~\citep{OGBench}. Figure~\ref{fig:swm_planning_success} reports goal offsets of \(50\), \(100\), and \(150\), with the execution budget set to three times the corresponding offset. We compare SWM+SLP with DINO-WM~\citep{DINO-WM}, TSLP~\citep{TSLP}, RC-aux~\citep{RC-aux}, AdaJEPA~\citep{AdaJEPA}, and LeWM~\citep{LeWM}. We also evaluate SWM+CEM, which uses the same learned world model but replaces spatially aware roadmap planning with CEM.

Across the nine environment--offset settings, SWM+SLP achieves an average success rate of \(96.1\%\), with individual results ranging from \(90.8\%\) to \(98.4\%\). At offsets of \(100\) and \(150\), SWM+SLP outperforms the strongest prior method by \(33.6\)--\(55.2\) percentage points and, at offset \(150\), SWM+CEM by \(25.2\)--\(33.6\) points. This same-model comparison isolates the benefit of the spatial heuristic and roadmap composition for longer-horizon planning.

\begin{figure*}[t]
\centering
\includegraphics[width=0.95\textwidth]{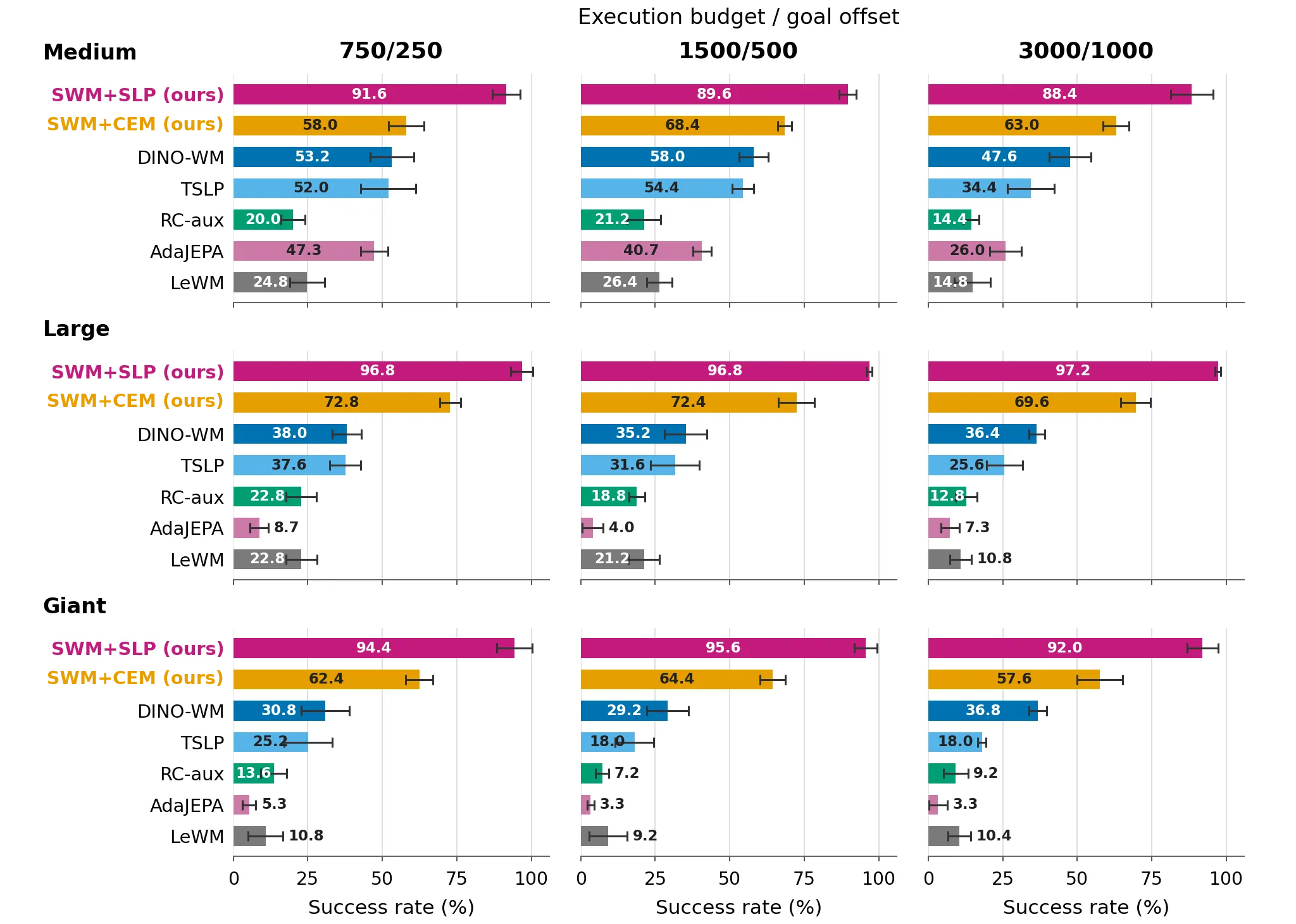}
\caption{
\textbf{Extended horizon planning success on OGBench PointMaze.}
Bars report mean success rates over five evaluation seeds (42--46), and error bars denote one standard deviation. 
Columns correspond to execution-budget/goal-offset settings, and rows correspond to maze environments.
% Exact numerical results are provided in Appendix Table~\ref{tab:pointmaze_planning}. Higher is better.
}
\label{fig:swm_planning_success_extended}
\end{figure*}

\paragraph{Extended-Horizon Planning.}
Figure~\ref{fig:swm_planning_success_extended} compares planning success
at execution budget/goal-offset settings of \(750/250\), \(1500/500\),
and \(3000/1000\). At the longest setting, SWM+SLP achieves success
rates of \(88.4\%\), \(97.2\%\), and \(92.0\%\) on PointMaze
\emph{Medium}, \emph{Large}, and \emph{Giant}, respectively,
outperforming SWM+CEM by \(25.4\), \(27.6\), and \(34.4\) percentage
points. Full numerical results and example trajectories are provided
in Appendix~\ref{app:planning_extended_horizons}.

\paragraph{Efficiency of Projected Landmark Retrieval.}
To evaluate H3, Table~\ref{tab:ogmaze_knn_search} compares landmark retrieval in the two-dimensional spatial projection with retrieval in the original \(192\)-dimensional latent space. At an execution budget/goal offset of \(450/150\), projected retrieval is \(5.7\times\)--\(11.4\times\) faster per query and reduces total \(k\)NN time by \(5.3\times\)--\(10.6\times\). Mean planning success also increases by \(1.6\)--\(6.8\) percentage points across the three environments. These results show that the spatial projection preserves planning-relevant neighborhood structure while substantially reducing landmark-retrieval cost. 

Together, these results support H1--H3: SWM learns spatially structured latent dynamics, SLP enables effective long-horizon planning, and projected-space retrieval accelerates landmark matching without degrading planning performance.

\begin{table*}[t]
\centering
\footnotesize
\renewcommand{\arraystretch}{0.85}
\caption{
Projected versus full-latent \(k\)NN retrieval on OGBench PointMaze. Results are means \(\pm\) standard deviations over five evaluation seeds (42--46), using 20,000 offline states at \(450/150\).
}
\label{tab:ogmaze_knn_search}
\small
\begin{tabular}{llrrrr}
\toprule
Environment & Search space & Dim. &
Time/query $\downarrow$ &
Total \(k\)NN time $\downarrow$ &
Success (\%) $\uparrow$ \\
\midrule
\multirow{2}{*}{Medium}
& Full latent
& 192
& $178.0 \pm 43.3\,\mu\mathrm{s}$
& $23.67 \pm 5.24\,\mathrm{s}$
& $89.2 \pm 6.9$ \\
& Spatial projection
& 2
& $\mathbf{15.6 \pm 0.8}\,\mu\mathrm{s}$
& $\mathbf{2.23 \pm 0.19}\,\mathrm{s}$
& $\mathbf{90.8 \pm 5.5}$ \\
\midrule
\multirow{2}{*}{Large}
& Full latent
& 192
& $112.6 \pm 3.8\,\mu\mathrm{s}$
& $15.17 \pm 0.74\,\mathrm{s}$
& $94.0 \pm 2.8$ \\
& Spatial projection
& 2
& $\mathbf{15.5 \pm 0.4}\,\mu\mathrm{s}$
& $\mathbf{2.25 \pm 0.07}\,\mathrm{s}$
& $\mathbf{98.4 \pm 1.5}$ \\
\midrule
\multirow{2}{*}{Giant}
& Full latent
& 192
& $87.0 \pm 2.9\,\mu\mathrm{s}$
& $11.10 \pm 0.67\,\mathrm{s}$
& $90.8 \pm 3.7$ \\
& Spatial projection
& 2
& $\mathbf{15.2 \pm 0.1}\,\mu\mathrm{s}$
& $\mathbf{2.09 \pm 0.16}\,\mathrm{s}$
& $\mathbf{97.6 \pm 1.5}$ \\
\bottomrule
\end{tabular}
\end{table*}

%% file: sec/6_conclusion.tex
\section{Conclusion}

% In this work, we introduced the Spatial World Model (SWM), a framework that learns spatially structured latent dynamics by organizing latent transitions along orthogonal and directionally ordered spatial directions. Our experiments demonstrate that the resulting latent space reflects the spatial organization of the environment while supporting effective goal-directed planning through a spatially aware latent heuristic. By transforming locally learned dynamics into structured representations, SWM provides a spatially aware, planning-oriented approach to latent world modeling.

In this work, we introduced the Spatial World Model (SWM), which learns spatially structured latent dynamics through mutually orthogonal spatial directions and directional ordering of the corresponding transition coefficients. Our experiments demonstrate that the resulting latent space reflects the spatial organization of the environment while supporting effective goal-directed planning through a spatially aware latent heuristic. Overall, SWM transforms entangled and geometrically unstructured latent dynamics into spatially structured representations, connecting local world-model predictions with long-horizon planning.

%% file: sec/7_acknowledgment.tex
\section{Acknowledgment}
\label{sec:Acknowledgment}

This research is sponsored by NSF, the Partnerships for Innovation grant (\#2329780) and TRINA Mothership project. We thank the Research Computing (RC) at Arizona State University (ASU) \citep{ASUSOL} and the NSF NAIRR program for their generous support in providing
computing resources. The views and opinions of the authors
expressed herein do not necessarily state or reflect those of
the funding agencies and employers.

%% file: sec/8_ai_use_statement.tex
\subsection*{AI use statement}

Generative AI tools were used to provide feedback on experimental design and presentation; check and refine mathematical notation; assist with literature retrieval, numerical aggregation, result interpretation, and figure and table preparation; and draft and revise manuscript text. All AI-assisted text, equations, citations, calculations, figures, and claims were reviewed and verified by the authors, who take responsibility for the final content.

%% file: sec/9_reproducibility_statement.tex
\subsection*{Reproducibility Statement}

Appendix~\ref{app:implementation} documents the model architecture,
training and planning hyperparameters, dataset processing, and evaluation
protocol. The remaining appendices provide complete quantitative results
and additional analyses supporting the paper's claims. We plan to release the code and experiment configurations in a subsequent version.

%% file: sec/Appendix.tex
\section{Appendix}

\subsection{Implementation Details}
\label{app:implementation}

\paragraph{Model Architecture.}
We follow the LeWM architecture~\citep{LeWM}, using ViT-Tiny as the
encoder and ViT-S as the predictor. The latent representation has
dimension \(D=192\). For PointMaze, we learn \(K=2\) spatial directions
corresponding to \(x\) and \(y\), with \(k=0\) and \(k=1\).
% , respectively.

\paragraph{Training Hyperparameters.}
We train each model for 20 epochs using Adam with a learning rate of \(5\times10^{-5}\) and a batch size of 512. We set the loss weights to \(\lambda_{\mathrm{orth}}=\lambda_{\mathrm{rank}}=0.1\) and use a ranking temperature of \(\tau_k=1.0\) for each spatial dimension \(k\). Model training uses random seed 42. All training and planning experiments are performed on an NVIDIA H100 GPU.

\paragraph{Dataset.}
We use the OGBench PointMaze \emph{Medium}, \emph{Large}, and
\emph{Giant} datasets~\citep{OGBench}. We use the agent coordinates
included with OGBench only to construct the state-transition labels
\(\Delta s_t\) during training; no additional annotations are required.
We form training transitions using a frame skip of 10 so that each
transition captures a larger and more visually distinguishable spatial
displacement. Each observation has a resolution of
\(224\times224\) pixels.

\paragraph{Planning Hyperparameters.}
We construct each latent roadmap from \(M=20{,}000\) offline landmarks.
The candidate action set contains eight action blocks, each comprising
10 actions. For each predicted transition, we retrieve
\(k_{\mathrm{nn}}=10\) candidate landmarks in the projected space and
select the closest candidate in the full latent space. We assign unit
cost to every roadmap edge, so \(g(i)\) equals the number of roadmap
edges from the start node to landmark \(i\). Because each edge represents
a fixed-length action block, this cost measures the number of action
blocks along the roadmap path. We set the heuristic weight to
\(\lambda_h=1.0\) and switch from roadmap guidance to CEM-based goal
refinement when
\[
\left\|V^\top\!\left(z_g-\operatorname{Enc}(o_t)\right)\right\|_2
\leq \epsilon_g,
\]
where \(\epsilon_g=5.0\). Once this condition is satisfied, SWM+SLP
uses CEM for one execution step toward \(z_g\), consuming one step of
the execution budget. For both the SWM+CEM baseline and this single-step
refinement, we use the CEM implementation and hyperparameters of
LeWM~\citep{LeWM} without modification.

\paragraph{Evaluation Protocol.}
For each execution-budget/goal-offset setting, we evaluate 50 episodes 
under five sampling seeds, \(\{42,43,44,45,46\}\). Each seed independently 
generates a set of start--goal pairs for that setting; consequently, 
evaluation sets differ across both seeds and goal offsets. All methods 
are evaluated on the same sampled episodes within each seed and setting. 
We report the mean and standard deviation across the five evaluation seeds.

\subsection{Direction-Sign Correction for Rank-N-Contrast Loss}
\label{app:direction_sign_correction}

The original Rank-N-Contrast (RnC) loss~\citep{RNC} orders representation similarities according to distances between continuous targets. For spatial dimension \(k\), its unsigned formulation compares
\begin{equation}
\left|
\Delta s_{i,k}-\Delta s_{j,k}
\right|,
\qquad
-
\left|
\Delta z_{i,k}^{\mathrm{proj}}
-
\Delta z_{j,k}^{\mathrm{proj}}
\right|,
\label{eq:rnc_unsigned}
\end{equation}
where \(\Delta s_{i,k}\) is the \(k\)-th component of the state transition and
\(\Delta z_{i,k}^{\mathrm{proj}}
=
v_k^\top\tilde{\Delta z}_i\)
is its corresponding projected latent-transition coefficient.

\begin{figure*}[t]
\centering
\includegraphics[width=0.95\textwidth]{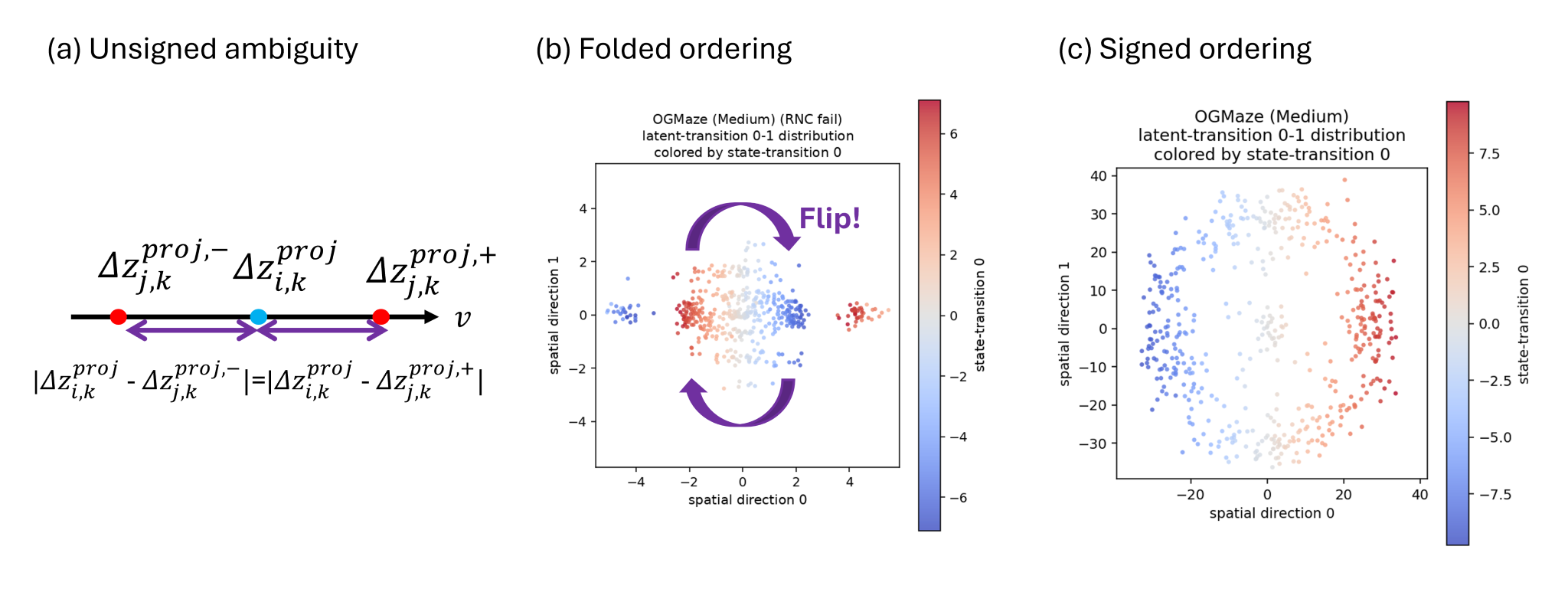}
\caption{
\textbf{Direction-sign correction for RnC.}
\textbf{(a)} Unsigned distances do not determine which side of an anchor should contain a projected transition.
\textbf{(b)} This ambiguity can produce a folded coefficient ordering.
\textbf{(c)} Signed comparisons orient the spatial direction and recover a monotonic relationship between the state-transition component and its projected latent coefficient.
}
\label{fig:swm_rnc_fail}
\end{figure*}

Eq.~\ref{eq:rnc_unsigned} depends only on absolute differences,
leaving the side of an anchor on which a coefficient lies unspecified.
As a result, reversed or folded coefficient orderings can satisfy similar unsigned pairwise relations, as illustrated in
Fig.~\ref{fig:swm_rnc_fail}(a,b).

We remove this ambiguity by replacing the unsigned quantities with signed differences:
\begin{equation}
r_{ij}^{(k)}
=
\Delta s_{i,k}-\Delta s_{j,k},
\qquad
q_{ij}^{(k)}
=
-\left(
\Delta z_{i,k}^{\mathrm{proj}}
-
\Delta z_{j,k}^{\mathrm{proj}}
\right)
=
\Delta z_{j,k}^{\mathrm{proj}} -
\Delta z_{i,k}^{\mathrm{proj}}.
\label{eq:rnc_signed}
\end{equation}
For an anchor \(i\) and comparison sample \(j\), RnC normalizes over the set
\begin{equation}
\mathcal{C}_{ij}^{(k)}
=
\left\{
\ell \in \{0,\ldots,N-1\}\setminus\{i\}
\;\middle|\;
r_{i\ell}^{(k)}
\ge
r_{ij}^{(k)}
\right\}.
\label{eq:rnc_comparison_set}
\end{equation}
The corresponding pairwise loss is
\begin{equation}
\mathcal{L}_{ij}^{(k)}
=
-\log
\frac{
\exp\!\left(q_{ij}^{(k)}/\tau_k\right)
}{
\displaystyle
\sum_{\ell\in\mathcal{C}_{ij}^{(k)}}
\exp\!\left(q_{i\ell}^{(k)}/\tau_k\right)
},
\label{eq:rnc_signed_loss}
\end{equation}
where \(\tau_k\) is the temperature for spatial dimension \(k\).

The comparison condition in Eq.~\ref{eq:rnc_comparison_set} satisfies
\begin{equation}
r_{i\ell}^{(k)}
\ge
r_{ij}^{(k)}
\quad\Longleftrightarrow\quad
\Delta s_{\ell,k}
\le
\Delta s_{j,k}.
\label{eq:rnc_state_order}
\end{equation}
Minimizing Eq.~\ref{eq:rnc_signed_loss} encourages \(q_{ij}^{(k)}>q_{i\ell}^{(k)}\). Because the anchor coefficient cancels, this corresponds to
\begin{equation}
\Delta z_{j,k}^{\mathrm{proj}}
>
\Delta z_{\ell,k}^{\mathrm{proj}}.
\label{eq:rnc_latent_order}
\end{equation}
Therefore, the signed objective encourages the monotonic ordering
\begin{equation}
\Delta s_{\ell,k}
<
\Delta s_{j,k}
\quad\Longrightarrow\quad
\Delta z_{\ell,k}^{\mathrm{proj}}
<
\Delta z_{j,k}^{\mathrm{proj}}.
\label{eq:rnc_monotonic_order}
\end{equation}
This correction fixes the orientation of each learned spatial direction and penalizes reversed or folded coefficient orderings. We apply the signed RnC loss independently to the scalar coefficients of each spatial direction and average the resulting losses across directions.

\clearpage
\subsection{Additional Analysis of Spatially Structured Latent Dynamics}
\label{app:spatial_structured}

We provide additional analyses of the two geometric properties underlying SWM: orthogonality and directional ordering. These results complement the quantitative rank-correlation results and latent-transition visualizations presented in the main paper.

\begin{figure*}[htbp]
\centering
\includegraphics[width=0.95\textwidth]{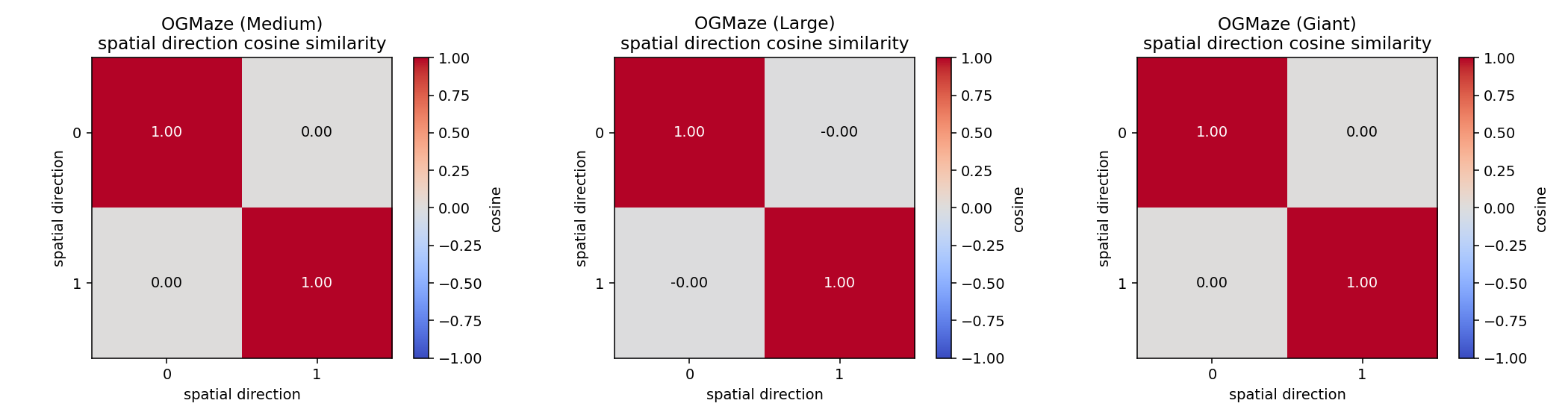}
\caption{
\textbf{Orthogonality of the learned spatial directions.}
Pairwise cosine-similarity matrices of the learned spatial directions on OGBench PointMaze \emph{Medium}, \emph{Large}, and \emph{Giant}. Diagonal entries equal one, while off-diagonal similarities are approximately zero, confirming that the learned spatial directions are mutually orthogonal.
}
\label{fig:swm_orthogonality}
\end{figure*}

\paragraph{Orthogonality of Spatial Directions.}
Fig.~\ref{fig:swm_orthogonality} reports the pairwise cosine similarities between the learned spatial directions. Across PointMaze \emph{Medium}, \emph{Large}, and \emph{Giant}, the diagonal similarities equal one, while the off-diagonal similarities are approximately zero. These results confirm that SWM consistently learns mutually orthogonal spatial directions across different environment scales.

\begin{figure*}[htbp]
\centering
\includegraphics[width=0.9\textwidth]{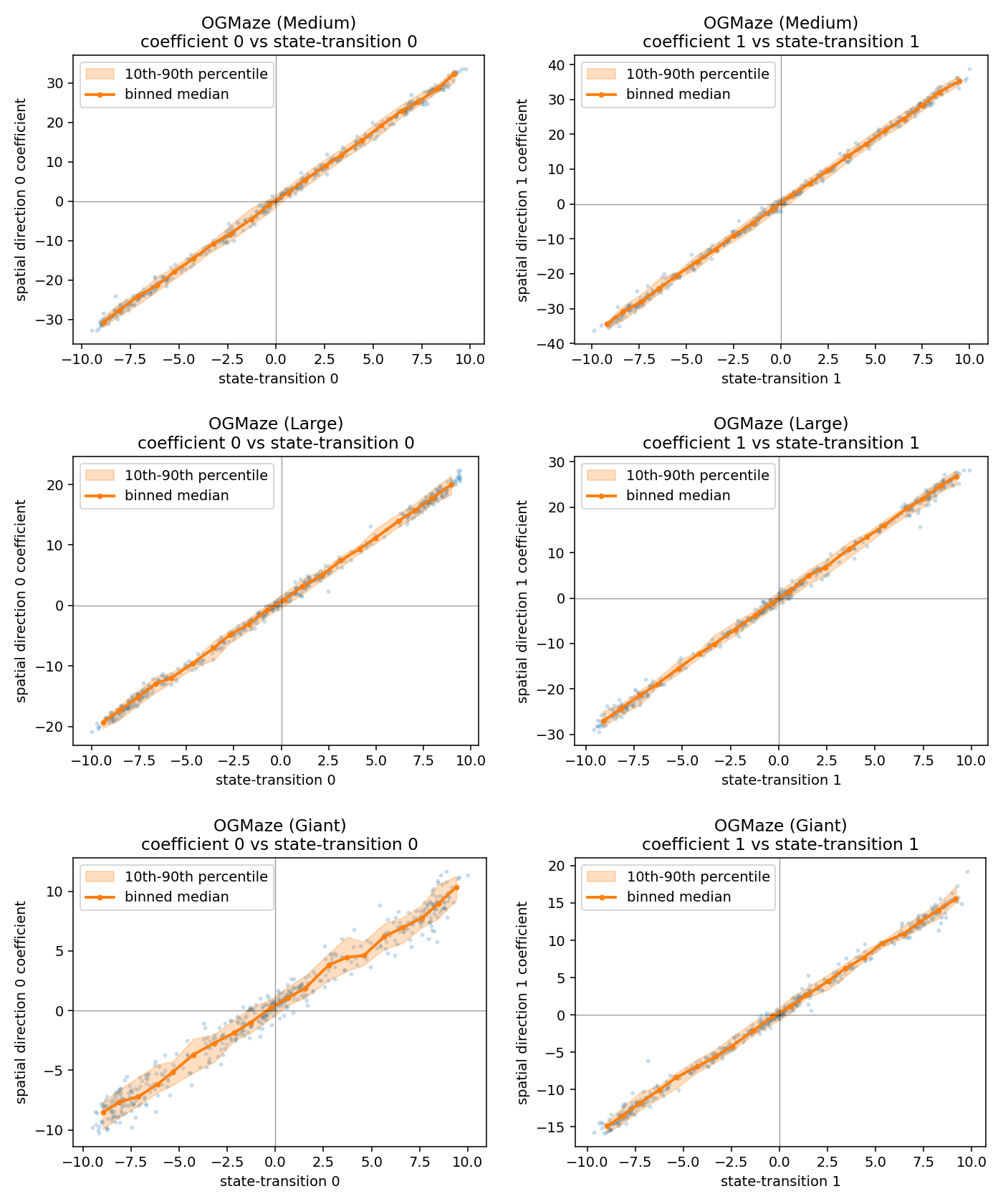}
\caption{
\textbf{Relationship between spatial state transitions and projected latent-transition coefficients.}
Rows correspond to OGBench PointMaze \emph{Medium}, \emph{Large}, and \emph{Giant}, while columns correspond to the \(x\)- and \(y\)-transition components, \(\Delta s_0\) (\(\Delta x\)) and \(\Delta s_1\) (\(\Delta y\)), respectively. Each panel plots the projected latent-transition coefficient \(v_k^\top\tilde{\Delta z}\) against the associated state-transition component \(\Delta s_k\). Blue points denote individual transitions, the orange curve shows the binned median, and the shaded region indicates the 10th--90th percentiles. The consistently increasing trends show that SWM preserves the ordering of each spatial state-transition component along its learned direction.
}
\label{fig:swm_relationship}
\end{figure*}

\paragraph{Directional Ordering.}
Fig.~\ref{fig:swm_latent_transition} compares the projected and state-transition distributions across all three PointMaze environments.
Fig.~\ref{fig:swm_relationship} provides a detailed visualization of the relationship between each spatial state-transition component $\Delta s_k$ and its corresponding projected latent-transition coefficient $v_k^\top\tilde{\Delta z}$. Across all environments and directions, the binned median increases consistently with the spatial state-transition value. This provides direct qualitative evidence that SWM preserves the relative ordering of spatial state transitions along their corresponding learned directions.

\begin{table}[htbp]
\centering
\caption{
Directional-ordering correlations on OGBench PointMaze. Each tuple reports the correlations for the \((\Delta x,\Delta y)\) transition components, respectively. Values closer to \(1\) indicate stronger directional ordering.
}
\label{tab:swm_spearman}
\small
\setlength{\tabcolsep}{5pt}
\begin{tabular}{lcc}
\toprule
Environment & Spearman's $\rho$ $\uparrow$ & Kendall's $\tau$ $\uparrow$ \\
\midrule
Medium & $(0.998,\;0.999)$ & $(0.975,\;0.974)$ \\
Large  & $(0.996,\;0.997)$ & $(0.951,\;0.962)$ \\
Giant  & $(0.992,\;0.996)$ & $(0.925,\;0.951)$ \\
\bottomrule
\end{tabular}
\end{table}

% \begin{figure*}[htbp]
% \centering
% \includegraphics[width=0.95\textwidth]{fig/swm_latent_transition.png}
% \caption{
% \textbf{Qualitative validation of spatial directional ordering.}
% Rows correspond to OGBench PointMaze \emph{Medium}, \emph{Large}, and \emph{Giant}. The left group shows projected latent transitions $V^\top\tilde{\Delta z}$, and the right group shows the corresponding spatial state transitions $(\Delta s_0,\Delta s_1)=(\Delta x,\Delta y)$. Within each group, the two plots are colored by $\Delta s_0,(\Delta x)$ and $\Delta s_1,(\Delta y)$, respectively. The matching color progressions show that each latent direction preserves the ordering of its corresponding state-transition component.
% }
% \label{fig:swm_latent_transition}
% \end{figure*}

\FloatBarrier
\subsection{Planning over Extended Horizons}
\label{app:planning_extended_horizons}

We extend the planning evaluation beyond the goal offsets considered in the main experiments using execution-budget/goal-offset settings of \(750/250\), \(1500/500\), and \(3000/1000\). All settings maintain a budget-to-offset ratio of \(3\). Results are reported as mean \(\pm\) standard deviation over five evaluation seeds.

\begin{figure*}[t]
\centering
\includegraphics[width=\textwidth]{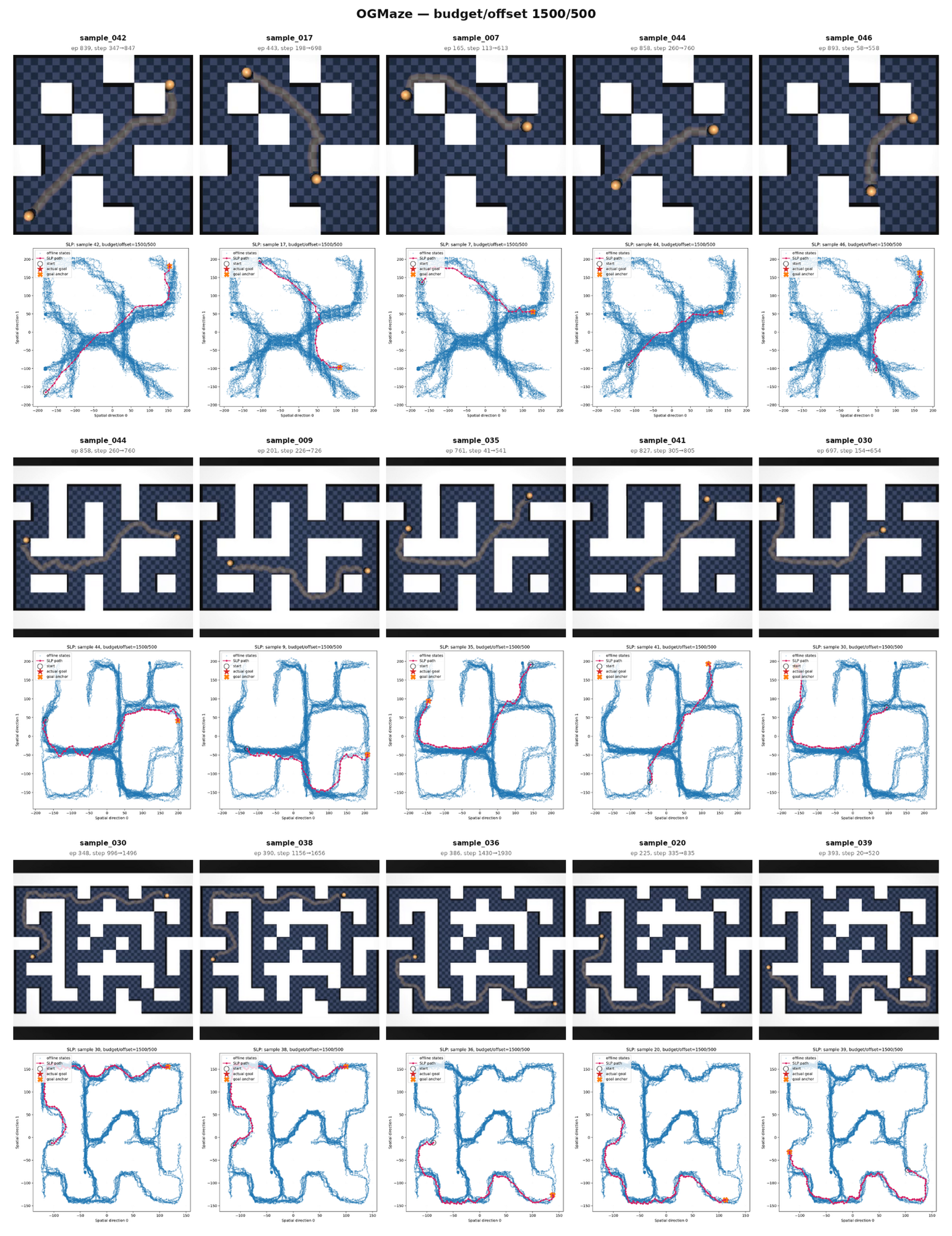}
\caption{
\textbf{Extended-horizon planning at $1500/500$.}
Five example episodes are shown for each PointMaze environment. For each environment, the upper row shows the executed trajectories, and the lower row shows the corresponding SLP paths in the learned spatial latent map.
}
\label{fig:extended_1500_500}
\end{figure*}

\begin{figure*}[t]
\centering
\includegraphics[width=\textwidth]{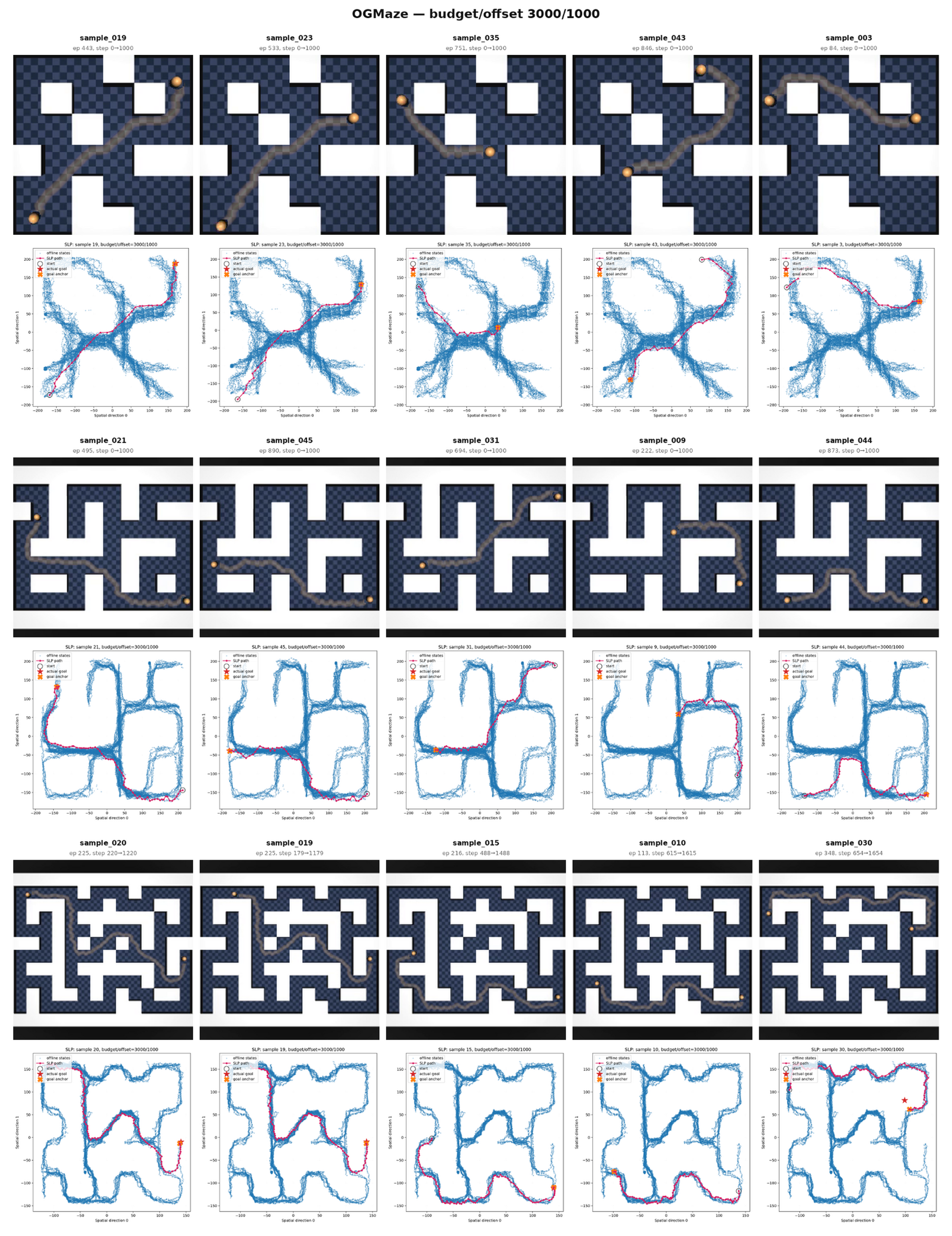}
\caption{
\textbf{Extended-horizon planning at $3000/1000$.}
Five example episodes are shown for each PointMaze environment. For each environment, the upper row shows the executed trajectories, and the lower row shows the corresponding SLP paths in the learned spatial latent map.
}
\label{fig:extended_3000_1000}
\end{figure*}

Table~\ref{tab:pointmaze_planning} reports the complete results for the standard settings shown in Fig.~\ref{fig:swm_planning_success}. Table~\ref{tab:pointmaze_planning_extended} shows that SWM+SLP remains effective over substantially longer horizons. At the longest setting of \(3000/1000\), it achieves success rates of \(88.4\%\), \(97.2\%\), and \(92.0\%\) on PointMaze \emph{Medium}, \emph{Large}, and \emph{Giant}, respectively. Relative to \(1500/500\), performance changes by only \(-1.2\), \(+0.4\), and \(-3.6\) percentage points across the three environments. Figures~\ref{fig:extended_1500_500} and~\ref{fig:extended_3000_1000} show example executed trajectories and their corresponding paths in the learned spatial latent maps.

% \begin{table}[htbp]
% \centering
% \caption{
% Extended-horizon planning success rate (\%) of SWM + SLP. Each setting is reported as execution budget/goal offset. Higher is better.
% }
% \label{tab:extended_horizon_planning}
% \small
% \begin{tabular}{lcc}
% \toprule
% Environment & $1500/500$ & $3000/1000$ \\
% \midrule
% PointMaze-Medium & 84 & 82 \\
% PointMaze-Large & 98 & 96 \\
% PointMaze-Giant & 98 & 94 \\
% \bottomrule
% \end{tabular}
% \end{table}

\begin{table*}[htbp]
\centering
\caption{
Planning success rate (\%) on OGBench PointMaze. Results are reported as mean \(\pm\) standard deviation across five evaluation seeds (42--46). Column labels denote execution budget/goal offset.
}
\label{tab:pointmaze_planning}
\resizebox{\textwidth}{!}{
\begin{tabular}{lccc|ccc|ccc}
\toprule
& \multicolumn{3}{c|}{PointMaze-Medium}
& \multicolumn{3}{c|}{PointMaze-Large}
& \multicolumn{3}{c}{PointMaze-Giant} \\
\cmidrule(lr){2-4}
\cmidrule(lr){5-7}
\cmidrule(lr){8-10}
Method
& 150/50 & 300/100 & 450/150
& 150/50 & 300/100 & 450/150
& 150/50 & 300/100 & 450/150 \\
\midrule
\textbf{SWM+SLP (ours)}
& 98.0 $\pm$ 1.3 & 92.8 $\pm$ 4.5 & 90.8 $\pm$ 5.5
& 94.8 $\pm$ 2.0 & 98.4 $\pm$ 1.5 & 98.4 $\pm$ 1.5
& 95.6 $\pm$ 3.2 & 98.4 $\pm$ 1.5 & 97.6 $\pm$ 1.5 \\
SWM+CEM
& 88.8 $\pm$ 2.7 & 64.0 $\pm$ 6.8 & 60.8 $\pm$ 1.0
& 100.0 $\pm$ 0.0 & 89.2 $\pm$ 6.1 & 73.2 $\pm$ 3.2
& 100.0 $\pm$ 0.0 & 82.4 $\pm$ 6.4 & 64.0 $\pm$ 7.3 \\
\midrule
DINO-WM~\citep{DINO-WM}
& 82.0 $\pm$ 4.0 & 58.4 $\pm$ 5.5 & 54.8 $\pm$ 5.9
& 76.8 $\pm$ 4.6 & 46.4 $\pm$ 6.1 & 36.0 $\pm$ 5.8
& 87.2 $\pm$ 3.0 & 61.6 $\pm$ 10.6 & 42.8 $\pm$ 11.5 \\
TSLP~\citep{TSLP}
& 99.6 $\pm$ 0.9 & 56.8 $\pm$ 7.6 & 52.4 $\pm$ 7.8
& 99.6 $\pm$ 0.9 & 62.8 $\pm$ 7.0 & 43.2 $\pm$ 5.4
& 98.0 $\pm$ 2.8 & 64.8 $\pm$ 9.7 & 30.0 $\pm$ 6.8 \\
RC-aux~\citep{RC-aux}
& 20.0 $\pm$ 5.1 & 18.4 $\pm$ 4.6 & 20.0 $\pm$ 6.2
& 28.4 $\pm$ 8.8 & 21.2 $\pm$ 4.8 & 24.8 $\pm$ 6.4
& 23.2 $\pm$ 10.3 & 15.6 $\pm$ 7.1 & 12.4 $\pm$ 5.5 \\
AdaJEPA~\citep{AdaJEPA}
& 53.2 $\pm$ 5.8 & 39.2 $\pm$ 5.8 & 36.4 $\pm$ 9.2
& 10.0 $\pm$ 2.8 & 6.4 $\pm$ 3.8 & 9.2 $\pm$ 5.0
& 12.0 $\pm$ 2.8 & 11.2 $\pm$ 3.3 & 6.4 $\pm$ 3.0 \\
LeWM~\citep{LeWM}
& 27.6 $\pm$ 5.0 & 25.6 $\pm$ 6.8 & 21.6 $\pm$ 6.5
& 29.2 $\pm$ 4.6 & 20.8 $\pm$ 7.3 & 23.6 $\pm$ 7.9
& 18.4 $\pm$ 5.0 & 12.8 $\pm$ 5.6 & 13.2 $\pm$ 5.0 \\
\bottomrule
\end{tabular}
}
\end{table*}

\begin{table*}[htbp]
\centering
\caption{
Extended-horizon planning success rate (\%) on OGBench PointMaze. Results are reported as mean \(\pm\) standard deviation across five evaluation seeds (42--46). Column labels denote execution budget/goal offset.
}
\label{tab:pointmaze_planning_extended}
\resizebox{\textwidth}{!}{
\begin{tabular}{lccc|ccc|ccc}
\toprule
& \multicolumn{3}{c|}{PointMaze-Medium}
& \multicolumn{3}{c|}{PointMaze-Large}
& \multicolumn{3}{c}{PointMaze-Giant} \\
\cmidrule(lr){2-4}
\cmidrule(lr){5-7}
\cmidrule(lr){8-10}
Method
& 750/250 & 1500/500 & 3000/1000
& 750/250 & 1500/500 & 3000/1000
& 750/250 & 1500/500 & 3000/1000 \\
\midrule
\textbf{SWM+SLP (ours)}
& 91.6 $\pm$ 4.6 & 89.6 $\pm$ 2.9 & 88.4 $\pm$ 7.1
& 96.8 $\pm$ 3.7 & 96.8 $\pm$ 1.0 & 97.2 $\pm$ 1.0
& 94.4 $\pm$ 5.9 & 95.6 $\pm$ 3.9 & 92.0 $\pm$ 5.2 \\
SWM+CEM
& 58.0 $\pm$ 5.9 & 68.4 $\pm$ 2.3 & 63.0 $\pm$ 4.4
& 72.8 $\pm$ 3.5 & 72.4 $\pm$ 6.1 & 69.6 $\pm$ 5.0
& 62.4 $\pm$ 4.6 & 64.4 $\pm$ 4.3 & 57.6 $\pm$ 7.7 \\
\midrule
DINO-WM~\citep{DINO-WM}
& 53.2 $\pm$ 7.3 & 58.0 $\pm$ 4.9 & 47.6 $\pm$ 7.1
& 38.0 $\pm$ 4.9 & 35.2 $\pm$ 7.2 & 36.4 $\pm$ 2.6
& 30.8 $\pm$ 8.1 & 29.2 $\pm$ 7.0 & 36.8 $\pm$ 3.0 \\
TSLP~\citep{TSLP}
& 52.0 $\pm$ 9.3 & 54.4 $\pm$ 3.6 & 34.4 $\pm$ 7.9
& 37.6 $\pm$ 5.2 & 31.6 $\pm$ 8.2 & 25.6 $\pm$ 6.1
& 25.2 $\pm$ 8.1 & 18.0 $\pm$ 6.5 & 18.0 $\pm$ 1.4 \\
RC-aux~\citep{RC-aux}
& 20.0 $\pm$ 4.0 & 21.2 $\pm$ 5.6 & 14.4 $\pm$ 2.6
& 22.8 $\pm$ 5.0 & 18.8 $\pm$ 2.7 & 12.8 $\pm$ 3.6
& 13.6 $\pm$ 4.3 & 7.2 $\pm$ 2.3 & 9.2 $\pm$ 4.1 \\
AdaJEPA~\citep{AdaJEPA}
& 47.3 $\pm$ 4.6 & 40.7 $\pm$ 3.1 & 26.0 $\pm$ 5.3
& 8.7 $\pm$ 3.1 & 4.0 $\pm$ 3.5 & 7.3 $\pm$ 3.1
& 5.3 $\pm$ 2.3 & 3.3 $\pm$ 1.2 & 3.3 $\pm$ 3.1 \\
LeWM~\citep{LeWM}
& 24.8 $\pm$ 5.8 & 26.4 $\pm$ 4.3 & 14.8 $\pm$ 6.1
& 22.8 $\pm$ 5.2 & 21.2 $\pm$ 5.2 & 10.8 $\pm$ 3.6
& 10.8 $\pm$ 5.9 & 9.2 $\pm$ 6.4 & 10.4 $\pm$ 3.8 \\
\bottomrule
\end{tabular}
}
\end{table*}

\subsection{Efficiency of Projected \(k\)NN Retrieval}
\label{app:projected_knn_efficiency}

Table~\ref{tab:ogmaze_knn_search_all} compares landmark retrieval in the learned two-dimensional spatial projection with retrieval in the original \(192\)-dimensional latent space across the three standard planning horizons.
Both variants use the same planner and offline bank of 20,000 landmarks, differing only in the space used for \(k\)NN search. For each of five evaluation seeds (42--46), we evaluate 50 episodes. Per-query latency is averaged over all queries within each evaluation, while total \(k\)NN time is accumulated over the complete evaluation.

Across all environments and planning horizons, projected retrieval reduces per-query latency by \(5.6\times\)--\(11.4\times\) and accumulated \(k\)NN time by \(5.3\times\)--\(10.6\times\). It also produces equal or higher mean planning success in every setting, with improvements ranging from \(1.2\) to \(6.8\) percentage points. These results show that the learned spatial projection substantially reduces landmark-retrieval cost while preserving planning-relevant neighborhood structure.

\FloatBarrier
\begin{table*}[htbp]
\centering
\caption{
Projected versus full-latent \(k\)NN retrieval across standard PointMaze horizons. Results are mean \(\pm\) standard deviation over five evaluation seeds (42--46; 50 episodes each), using 20,000 landmarks.
}
\label{tab:ogmaze_knn_search_all}
\small
\setlength{\tabcolsep}{4pt}
\begin{tabular}{lllrrrr}
\toprule
Environment & Budget/offset & Search space & Dim. &
Time/query \(\downarrow\) &
Total \(k\)NN time \(\downarrow\) &
Success (\%) \(\uparrow\) \\
\midrule
\multirow{6}{*}{Medium}
& \multirow{2}{*}{\(150/50\)}
& Full latent          & 192 & \(158.8 \pm 41.6\,\mu\mathrm{s}\) &
\(21.27 \pm 5.93\,\mathrm{s}\) & \(92.4 \pm 4.3\) \\
& & Spatial projection & 2 &
\(\mathbf{15.4 \pm 0.1}\,\mu\mathrm{s}\) &
\(\mathbf{2.20 \pm 0.10}\,\mathrm{s}\) &
\(\mathbf{98.0 \pm 1.3}\) \\
\cmidrule(lr){2-7}
& \multirow{2}{*}{\(300/100\)}
& Full latent          & 192 & \(154.0 \pm 22.6\,\mu\mathrm{s}\) &
\(20.65 \pm 3.54\,\mathrm{s}\) & \(91.6 \pm 5.3\) \\
& & Spatial projection & 2 &
\(\mathbf{15.4 \pm 0.2}\,\mu\mathrm{s}\) &
\(\mathbf{1.96 \pm 0.42}\,\mathrm{s}\) &
\(\mathbf{92.8 \pm 4.5}\) \\
\cmidrule(lr){2-7}
& \multirow{2}{*}{\(450/150\)}
& Full latent          & 192 & \(178.0 \pm 43.3\,\mu\mathrm{s}\) &
\(23.67 \pm 5.24\,\mathrm{s}\) & \(89.2 \pm 6.9\) \\
& & Spatial projection & 2 &
\(\mathbf{15.6 \pm 0.8}\,\mu\mathrm{s}\) &
\(\mathbf{2.23 \pm 0.19}\,\mathrm{s}\) &
\(\mathbf{90.8 \pm 5.5}\) \\
\midrule
\multirow{6}{*}{Large}
& \multirow{2}{*}{\(150/50\)}
& Full latent          & 192 & \(115.2 \pm 6.0\,\mu\mathrm{s}\) &
\(15.51 \pm 0.88\,\mathrm{s}\) & \(89.2 \pm 3.7\) \\
& & Spatial projection & 2 &
\(\mathbf{15.2 \pm 0.1}\,\mu\mathrm{s}\) &
\(\mathbf{2.24 \pm 0.05}\,\mathrm{s}\) &
\(\mathbf{94.8 \pm 2.0}\) \\
\cmidrule(lr){2-7}
& \multirow{2}{*}{\(300/100\)}
& Full latent          & 192 & \(112.8 \pm 3.4\,\mu\mathrm{s}\) &
\(15.19 \pm 0.69\,\mathrm{s}\) & \(92.8 \pm 2.7\) \\
& & Spatial projection & 2 &
\(\mathbf{15.3 \pm 0.1}\,\mu\mathrm{s}\) &
\(\mathbf{2.18 \pm 0.12}\,\mathrm{s}\) &
\(\mathbf{98.4 \pm 1.5}\) \\
\cmidrule(lr){2-7}
& \multirow{2}{*}{\(450/150\)}
& Full latent          & 192 & \(112.6 \pm 3.8\,\mu\mathrm{s}\) &
\(15.17 \pm 0.74\,\mathrm{s}\) & \(94.0 \pm 2.8\) \\
& & Spatial projection & 2 &
\(\mathbf{15.5 \pm 0.4}\,\mu\mathrm{s}\) &
\(\mathbf{2.25 \pm 0.07}\,\mathrm{s}\) &
\(\mathbf{98.4 \pm 1.5}\) \\
\midrule
\multirow{6}{*}{Giant}
& \multirow{2}{*}{\(150/50\)}
& Full latent          & 192 & \(85.4 \pm 1.5\,\mu\mathrm{s}\) &
\(10.90 \pm 0.59\,\mathrm{s}\) & \(94.0 \pm 4.4\) \\
& & Spatial projection & 2 &
\(\mathbf{15.3 \pm 0.2}\,\mu\mathrm{s}\) &
\(\mathbf{1.87 \pm 0.25}\,\mathrm{s}\) &
\(\mathbf{95.6 \pm 3.2}\) \\
\cmidrule(lr){2-7}
& \multirow{2}{*}{\(300/100\)}
& Full latent          & 192 & \(92.9 \pm 6.6\,\mu\mathrm{s}\) &
\(11.89 \pm 1.42\,\mathrm{s}\) & \(92.4 \pm 2.3\) \\
& & Spatial projection & 2 &
\(\mathbf{15.3 \pm 0.3}\,\mu\mathrm{s}\) &
\(\mathbf{2.06 \pm 0.21}\,\mathrm{s}\) &
\(\mathbf{98.4 \pm 1.5}\) \\
\cmidrule(lr){2-7}
& \multirow{2}{*}{\(450/150\)}
& Full latent          & 192 & \(87.0 \pm 2.9\,\mu\mathrm{s}\) &
\(11.10 \pm 0.67\,\mathrm{s}\) & \(90.8 \pm 3.7\) \\
& & Spatial projection & 2 &
\(\mathbf{15.2 \pm 0.1}\,\mu\mathrm{s}\) &
\(\mathbf{2.09 \pm 0.16}\,\mathrm{s}\) &
\(\mathbf{97.6 \pm 1.5}\) \\
\bottomrule
\end{tabular}
\end{table*}

\subsection{Ablation: Ranking without Orthogonal Spatial Directions}
\label{app:loss_ablation}

We test whether applying ranking directly to the shared latent-transition
space is sufficient to learn spatially organized world-model dynamics.
We train an ablated model with
\(\mathcal{L}_{\mathrm{pred}}+\mathcal{L}_{\mathrm{rank}}\), without
\(\mathcal{L}_{\mathrm{orth}}\) or separate spatial directions. Following
the original RnC formulation, the ranking loss operates directly on the
full-dimensional latent-transition vectors:
\begin{equation}
\mathcal{L}_{\mathrm{rank}}
=
\frac{1}{K}
\sum_{k=0}^{K-1}
\mathcal{L}_{\mathrm{RnC}}
\left(
\{\Delta z_i\}_{i=0}^{N-1},
\{\Delta s_{i,k}\}_{i=0}^{N-1}
\right).
\label{eq:full_latent_ranking_ablation}
\end{equation}
Thus, the ranking objectives associated with all state-transition
components act on the same latent vectors \(\Delta z_i\). RnC can
organize latent similarities according to each continuous target without
requiring projection axes; however, multiple ranking objectives must
simultaneously organize the same shared representation.

\begin{figure*}[htbp]
\centering
\includegraphics[width=0.85\textwidth]
{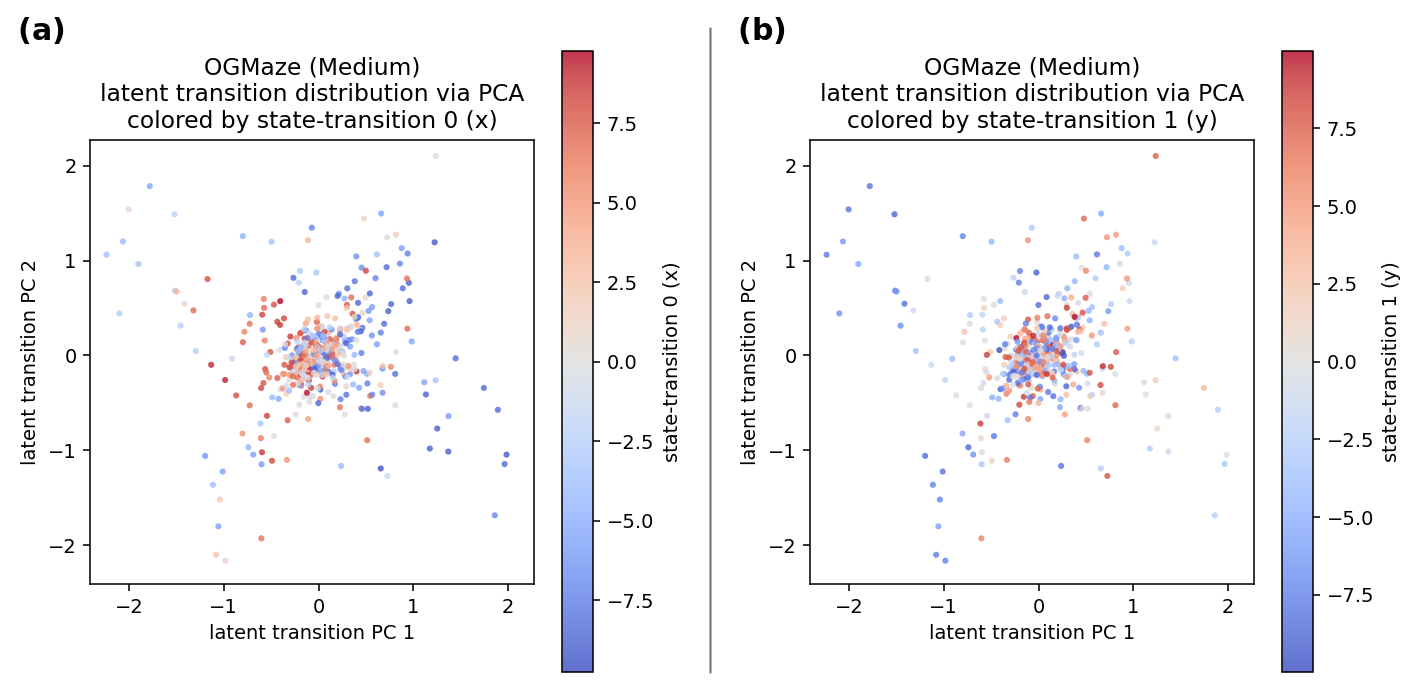}
\caption{
\textbf{Full-latent ranking without orthogonal spatial directions.}
RnC is applied directly to the full latent-transition vectors
\(\Delta z_i\). PCA is subsequently applied to these vectors only for
visualization and does not use SWM's learned spatial projection. Points
are colored by \textbf{(a)} \(x\) and \textbf{(b)} \(y\) state
transitions. The intermingled colors and absence of consistent
directional progressions agree with the near-zero validation
correlations in Table~\ref{tab:pred_rank_ablation}.
}
\label{fig:pred_rank_ablation}
\end{figure*}

We evaluate the resulting latent transitions after the same 20-epoch
training schedule used for SWM. Table~\ref{tab:pred_rank_ablation}
reports rank correlations computed directly between the full
latent-transition vectors and the corresponding \(\Delta x\) and
\(\Delta y\) state-transition components. Both Spearman's \(\rho\) and
Kendall's \(\tau\) remain close to zero. Figure~\ref{fig:pred_rank_ablation} provides the corresponding
PCA visualization, in which positive and negative state transitions
remain intermingled without consistent directional progressions. Although
the latent transitions retain nonzero variation, the combined objective
does not converge to a stable, spatially ordered latent organization.

This behavior is consistent with the collapse phenomenon discussed in
Domain Expansion~\citep{DE}: multiple objectives acting on the same
latent representation can interfere with one another and prevent the
emergence of distinct factors. SWM addresses this interference by
separating the state-transition components across mutually orthogonal
latent directions and applying directional ranking independently along
each direction. Orthogonality and ranking therefore play complementary
roles in enabling the prediction and spatial-organization objectives to
converge jointly. Because the ablated world model does not converge to
the intended spatial organization under the same training schedule, we
do not evaluate its downstream planning performance.

\begin{table}[htbp]
\centering
\caption{
\textbf{Full-latent ranking without orthogonal spatial directions.}
Epoch-20 validation rank correlations on OGBench PointMaze-Medium.
Each row reports the correlation between the full latent-transition
vectors \(\Delta z\) and the corresponding state-transition component,
\(\Delta x\) or \(\Delta y\).
}
\label{tab:pred_rank_ablation}
\small
\setlength{\tabcolsep}{5pt}
\begin{tabular}{lcc}
\toprule
State transition
& Spearman's \(\rho\)
& Kendall's \(\tau\) \\
\midrule
\(\Delta x\) & 0.008 & 0.005 \\
\(\Delta y\) & 0.034 & 0.024 \\
\bottomrule
\end{tabular}
\end{table}

\FloatBarrier
\subsection{Discussion and limitations}
\label{app:discussion_n_limitations}

\paragraph{Ordinal Latent Heuristic.}
Directional ranking is designed to preserve the monotonic ordering between projected latent-transition coefficients and their corresponding spatial state-transition components, rather than to learn a numerically linear or metrically calibrated mapping. Accordingly, \(h(i; z_g)\) serves as a relative reference for goal direction and proximity instead of an exact estimate of spatial distance or remaining roadmap cost. This ordered structure provides explicit directional guidance that is not readily available in conventional unstructured latent spaces, and our experiments demonstrate its effectiveness for long-horizon planning. Since the heuristic is not calibrated to roadmap cost, we use it for A*-style search without claiming admissibility, consistency, or shortest-path optimality. Learning metrically calibrated spatial directions while preserving their ordering structure is an interesting direction for future work.